\documentclass[letterpaper]{article} 
\usepackage{aaai2027}  
\usepackage[hyphens]{url}  
\usepackage{graphicx} 
\usepackage{natbib}  
\usepackage{caption} 
\usepackage{algorithm}
\usepackage{algorithmic}

\definecolor{cvprblue}{rgb}{0.21,0.49,0.74}
\definecolor{lightorange}{RGB}{255, 235, 200}
\definecolor{lightblue}{RGB}{220, 235, 255}
\definecolor{cvprblue}{rgb}{0.21,0.49,0.74}
\usepackage{xcolor}
\definecolor{mygray}{gray}{.9}
\definecolor{mypink}{rgb}{.99,.91,.95}
\definecolor{mycyan}{RGB}{230,240,255}
\usepackage{xcolor}

\usepackage{colortbl}
\definecolor{idealcol}{RGB}{90,110,120}   
\definecolor{realcol}{RGB}{0,120,60}      

\usepackage{bbding}

\usepackage{algorithm}      
\usepackage{array}
\usepackage{textcomp}
\usepackage{url}
\usepackage{verbatim}
\usepackage{graphicx}
\usepackage{cite}
\usepackage{multirow}
\usepackage{booktabs}
\usepackage{caption}
\usepackage{graphicx}
\usepackage{float} 
\usepackage{textcomp}
\usepackage{colortbl}  
\usepackage{xcolor}
\usepackage{array}   
\usepackage{booktabs}           
\usepackage{graphicx}           
\usepackage[table]{xcolor}      
\usepackage{multirow}           
\usepackage{makecell}           

\usepackage{capt-of} 
\usepackage{booktabs,multirow,makecell}
\usepackage[table]{xcolor}
\usepackage{bbding}
\usepackage{pifont}
\usepackage{amsmath}
\usepackage{amssymb}

\usepackage{newfloat}
\usepackage{listings}
\DeclareCaptionStyle{ruled}{labelfont=normalfont,labelsep=colon,strut=off} 
\floatstyle{ruled}
\newfloat{listing}{tb}{lst}{}
\floatname{listing}{Listing}

\usepackage{booktabs}

\title{	
RealCASSI: Bridging the Simulation-to-Real Gap in Spectral Snapshot Compressive Imaging with Physics-Guided One-Step Diffusion}

\author{
    Yihong Leng\textsuperscript{\rm 1,\rm 2}\equalcontrib,
    Siming Zheng\textsuperscript{\rm 2}\equalcontrib,
    Jinwei Chen\textsuperscript{\rm 2},
    Bo Li\textsuperscript{\rm 2},
    Jiaojiao Li\textsuperscript{\rm 1}\corresponding,
    Peng-Tao Jiang\textsuperscript{\rm 2}\corresponding
}

\affiliations{
    \textsuperscript{\rm 1}Xidian University, Xi'an, China\\
    \textsuperscript{\rm 2} vivo BlueImage Lab, vivo Mobile Communication Co., Ltd., China
        \\ {\footnotesize\textsuperscript{*} These authors contributed equally. Work was done during intern at vivo.}
    {\footnotesize\textsuperscript{\ensuremath{\dagger}} Corresponding authors.} \\
    {Project Page: https://superiorleo.github.io/RealCASSI/.}
}

\begin{document}

\twocolumn[{%
    \renewcommand\twocolumn[1][]{#1}%
    
    \maketitle

    \vspace{-1.5em}

    \begin{center}
        \begin{minipage}{0.98\textwidth}
            \centering
            \includegraphics[
                width=\linewidth
            ]{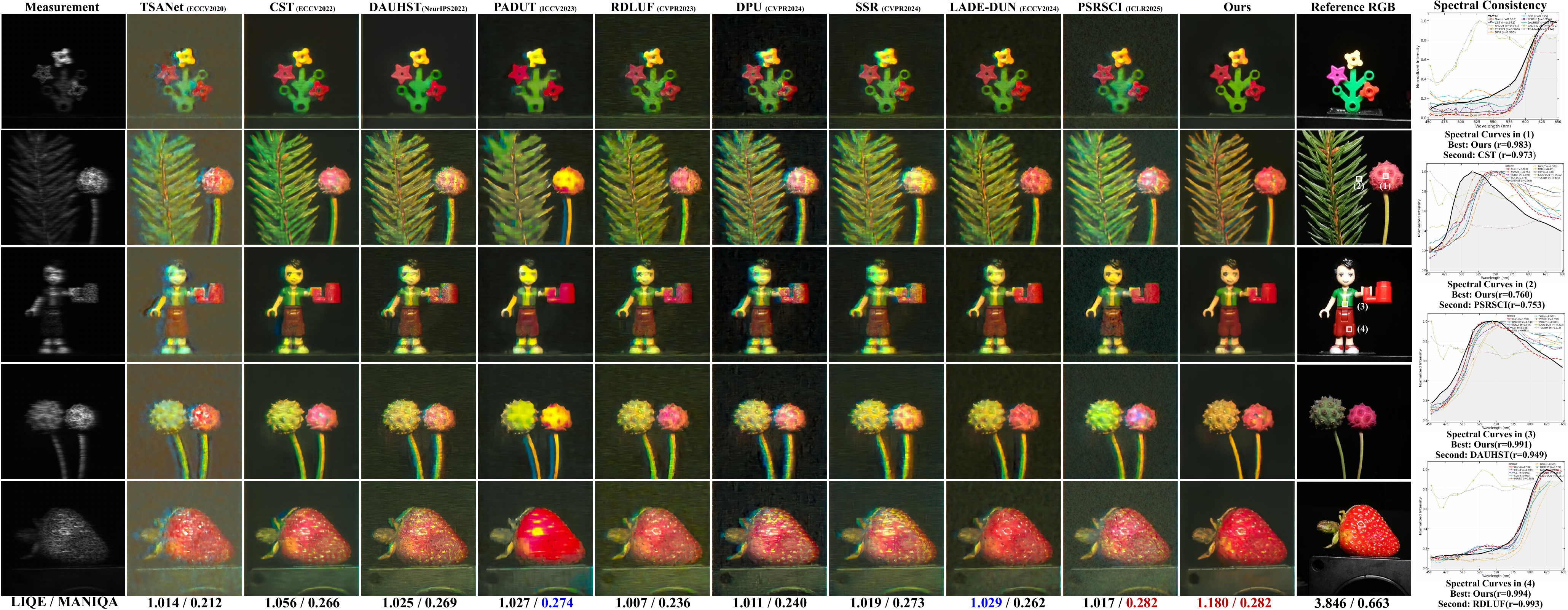}
            \captionof{figure}{
                \textbf{Real-world Comparisons.}
                All reconstructed HSIs are reprojected into sRGB using a
                unified process, where Ours produces markedly cleaner and
                more perceptually faithful results. 
                In the absence of full-scene ground-truth HSIs, spectrometer measurements collected at selected spatial regions are used as reference spectra to evaluate the spectral fidelity.
            }
            \vspace{-2pt}
            \label{fig:teaser}
        \end{minipage}
    \end{center}

}]

\begin{abstract}
Enhancing reconstruction performance on real data is essential for driving the practical deployment of CASSI in real-world scenes.
Existing methods are mainly developed and evaluated under compression-only simulation protocols with limited noise modeling, leaving key imaging-induced degradations in real systems insufficiently considered, which results in a substantial simulation-to-real performance gap.
To narrow this gap, we first develop a real-world degradation pipeline that jointly models both compression- and imaging-induced degradations.
Building upon this, we introduce RealCASSI, a physics-guided generative unfolding framework that formulates measurement prior and physics structural prior within a learnable optimization. 
In detail, physics structural prior is derived from a one-step Stable Diffusion model to embody RealCASSI with delicate and realistic structures.
Furthermore, we design a Physics-Guided Structural Fusion module that leverages the physical coded mask to adaptively fuse diffusion-based structural details and spectral correlations.
In addition, an Unfolding-aware Perceptual Optimization strategy is introduced to progressively enhance each unfolding stage.
Finally, we construct RealCASSI-Benchmark based on this pipeline to enable controlled evaluation under realistic CASSI degradations.
Extensive indoor and outdoor experiments in both the spatial and spectral domains demonstrate that RealCASSI achieves high-fidelity reconstruction on real measurements, while RealCASSI-Benchmark provides a reliable evaluation protocol and reproducible baselines for future real-world CASSI research.

\end{abstract}


\vspace{-8pt}

\section{Introduction}
\label{sec:intro}
Coded aperture snapshot spectral imaging (CASSI) \cite{wagadarikar2008SD-CASSIAO, wang2015CASSICVPR,zheng2021PNPPR, meng2020TSANetECCV} enables efficient hyperspectral image (HSI) acquisition by projecting the 3D HSI onto a 2D detector with a coded aperture and dispersive optics.
The inevitable loss due to compression makes it a severely ill-posed inverse problem to reconstruct high-fidelity HSIs from such compressed measurements.

\begin{figure*}[!t]
	\centering
	\includegraphics[width=0.85\textwidth]{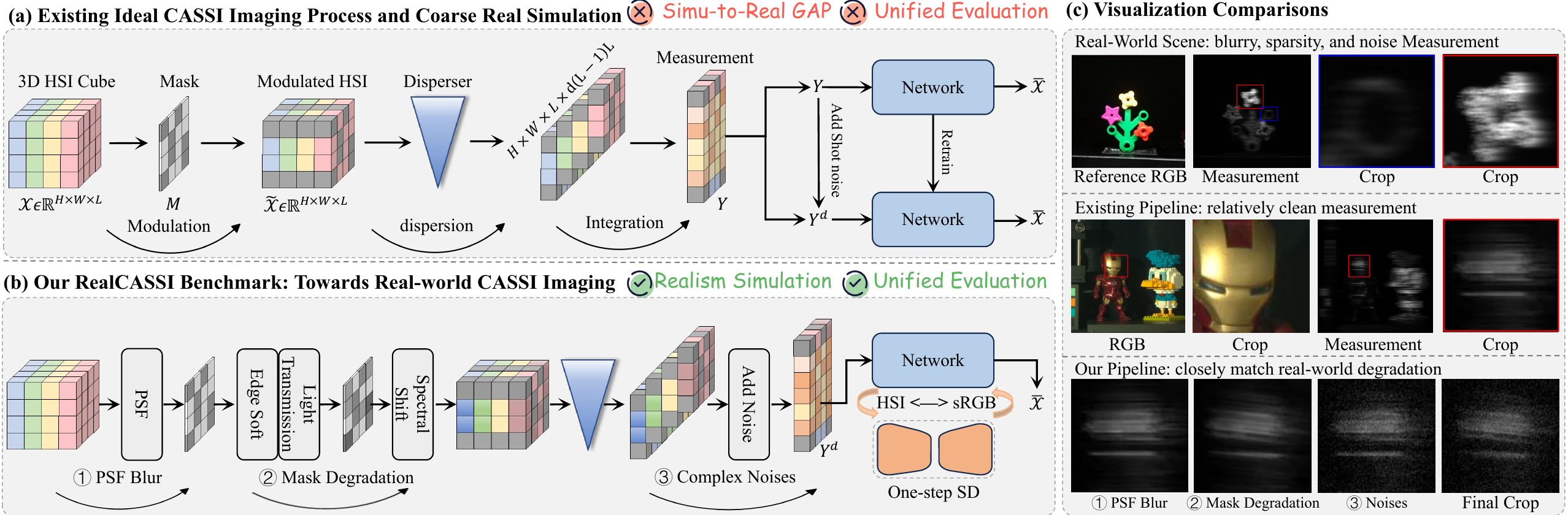}%
    \vspace{-0.2cm}
	\caption{ \textbf{Pipeline Comparisons.} (a) Conventional pipeline focuses on the compression process with an relatively ideal imaging condition and adding shot noises to retrain the network when applying in real world. It introduces a clear Simu-to-Real Gap. (b) Our synthetic degradation pipeline considers both compression and imaging-induced degradations, such as PSF, mask imperfections, chromatic dispersion, and noises. (c) Our pipeline simulates more realistic measurements than existing pipeline.
    }
	\label{image_process_all}
    \vspace{-16pt}
\end{figure*}

However, most existing methods are developed and primarily evaluated under relatively idealized compression-only imaging assumptions in Fig.~\ref{image_process_all}(a), which do not fully reflect the complex degradations in practical CASSI systems. 
As a result, models that perform well under simulated protocols often degrade noticeably when applied to real scenes, exhibiting artifacts and noisy backgrounds. Crucially, relatively high spatial quality does not necessarily guarantee spectral fidelity: even visually sharp reconstructions may yield spectral curves that deviate from the spectrometer-measured reference spectra, as shown in Fig.~\ref{fig:teaser}.
We attribute two major factors behind this simulation-to-real (Simu-to-Real) failure:

\textbf{Challenge 1: Incomplete coverage of real-system degradations.} Existing simulated CASSI pipelines and evaluation benchmarks mainly focus on the compression process. When transferring to real systems, a common practice is to retrain or fine-tune models with shot noises, while other critical imaging-induced degradations, such as optical blur, mask imperfections, geometric misalignment, and complex noises, are often not explicitly modeled or systematically evaluated in Fig.~\ref{image_process_all}(c). 
This pipeline–reality mismatch makes the learned inverse mapping brittle to real measurements and leads to performance drops.

\textbf{Design choices.} To address this issue, we construct a synthetic real-world degradation pipeline, as shown in Fig.~\ref{image_process_all}(b).
It explicitly models key real-world degradations, including wavelength-dependent point spread functions (PSF), mask imperfections, chromatic dispersion and warping, and noise. 
By enforcing physical consistency during simulation, the pipeline closely matches real-world degradations, thereby narrowing the Simu-to-Real gap and offering a more reliable data foundation for subsequent reconstruction learning.

\textbf{Challenge 2: Weak priors in real-world scenes.}
Beyond pipeline mismatch, real-world degradations also challenge the priors exploited by existing models. 
For example, typical deep unfolding methods rely on measurement priors extracted from observed data, but under severe degradations, such priors become unreliable for reconstruction.
Recently, researchers have explored diffusion-based generative models to learn more strong structural priors.
In specific, LADE-DUN~\cite{wu2024LADEECCV} introduces a diffusion model trained on clean HSIs to enhance reconstruction quality.
However, the limited availability of HSIs restricts the expressiveness of the learned priors.
Alternatively, large-scale pretrained Stable Diffusion (SD) \cite{sd21-base} with massive natural images, possesses far richer structural and semantic information.
PSR-SCI~\cite{zeng2025spectralICLR} decomposes the reconstructed HSI in an unmixing subspace, and then leverages the pretrained SD to refine the high-frequency details via multi-step processes.
While effective, this approach performs refinement in a transformed spectral subspace as a separate stage, which may not fully align with SD’s native sRGB statistics.
Moreover, the multi-step diffusion sampling introduces considerable computational overhead.

\textbf{Design choices.} To address the second challenge, we propose a physics-guided generative unfolding framework, termed \textbf{RealCASSI}.
The core idea is to jointly format two complementary priors into the unfolding process: a measurement prior that tailored to compression-induced degradation, and a physics structural prior that compensates for imaging-induced degradation.
First, we introduce a lightweight LoRA-based one-step fine-tuning strategy on SD and construct a bidirectional HSI–sRGB mapping for joint optimization.
We further present a Physics-guided Structural Fusion (PGSF) module to coordinate two complementary priors, where the physical coded mask is exploited as an encoding-strength map to regulate their interaction during unfolding.
This physics-guided fusion keeps the reconstruction consistent with the measurement formation while benefiting from the rich structural knowledge provided by SD, jointly improving the fidelity and stability under complex real-world degradations.
Inspired by direct preference optimization \cite{rafailov2023DPONips}, an Unfolding-guided Perceptual Optimization (UPO) strategy is proposed to impose progressively strengthened perceptual contrastive constraints during the unfolding process.
Finally, we build the RealCASSI-Benchmark on our synthetic pipeline, establishing a solid prototype for method evaluation.
In summary, our main contributions are as follows:
\vspace{-4pt}
\begin{enumerate}
    \item{ 
    We design a physically consistent degradation pipeline that models real-world CASSI imaging degradations.
    }
    \item{
    We introduce unfolding-based RealCASSI equipped with PGSF, UPO and diffusion prior, which achieves  high-fidelity reconstruction under complex degradations and the best real-data visual quality ever.
    }
    \item{
    We build the RealCASSI-Benchmark, offering a reliable evaluation protocol for real-world CASSI reconstruction. Extensive experiments verify that RealCASSI delivers outstanding performance on real measurements.
    }
\end{enumerate}

\vspace{-10pt}
\section{Related Work}
\label{sec:related work}
\vspace{-2pt}

\subsection{CASSI Reconstruction Methods}
\vspace{-2pt}

\noindent{\textbf{Prior-based and End-to-end.}}
Early prior-base approaches~\cite{bioucas2007PriorTIP,liu2018PriorPAMI,zheng2021PNPPR} leverage hand-crafted priors on HSI, such as sparsity~\cite{kittle2010SparsityAO}, low-rankness~\cite{liu2018rankPAMI,zhang2021rankCVPR}, total variation~\cite{yuan2016TVICIP}, or learned priors~\cite{zheng2021PNPPR} . 
These methods offer interpretability but suffer from heavy computational costs and tend to produce over-smoothed results.
In contrast, end-to-end deep networks~\cite{yorimoto2021hypermixnetICCV,cai2022MSTCVPR,hu2022hdnetCVPR} learn a direct mapping from the 2D measurement to the 3D HSI. 
They achieve fast inference and superior performance on simulated data, but at the cost of explainability and robustness.


\noindent{\textbf{Deep Unfolding.}}
\cite{huang2021DGSMPCVPR,zhang2022herosnetCVPR,cai2022DAUNetNips,dong2023RDLUF,zhang2024SSRCVPR,zhang2024dpuCVPR} unroll the optimization into a fixed number of stages, creating a deep network that is both high-performing and interpretable. 
Representative instances differ along three axes:
1) different update rules, including first-order, second-order~\cite{zhang2024dpuCVPR}, or ADMM~\cite{li2023PADUTICCV},
2) the proximal module (prior learning), like GSM~\cite{huang2021DGSMPCVPR}, CNN~\cite{zhang2022herosnetCVPR}, or Transformer~\cite{zhang2024SSRCVPR},
and 3) various compression degradations~\cite{cai2022DAUNetNips}.

\noindent{\textbf{The Simu-to-Real Gap.}}
Despite their progress, the aforementioned methods are developed with a pipeline of compression-induced degradation, failing to represent the complex degradations in real CASSI systems. It leads to a significant Simu-to-Real gap, shown as a dramatic performance drop on real-world scenes.

\vspace{-6pt}
\subsection{Diffusion Model in Image Reconstruction}
\vspace{-4pt}
Diffusion models ~\cite{esser2024DMICML,ho2020DMNIPs,rombach2022DMCVPR} 
model data distributions through iterative denoising and have shown strong performance 
in super-resolution~\cite{wang2024SRDMCVPR,wu2025realism}, 
inpainting~\cite{rombach2022InpaitingCVPR}, and deblurring~\cite{spetlik2024DeblurWACV}. 
The advent of large-scale text-to-image models like Stable Diffusion (SD)
~\cite{rombach2022SDCVPR} demonstrated an unprecedented ability to generate diverse and high-fidelity images. 
Furthermore, accelerated variants such as one-step diffusion~\cite{wu2024OSEDiffNIPs, liu2025one, wang2025osdfaceCVPR} reduce inference costs.
For HSI reconstruction, LADE-DUN~\cite{wu2024LADEECCV} first introduced a diffusion prior from clean HSIs. However, its prior is learned exclusively from small-scale HSI datasets, limiting the prior's diversity.
PSRSCI~\cite{zeng2025spectralICLR} leverages pretrained SD to refine high-frequency details based on the former coarse HSI via multi-step sampling in an unmixing subspace. 
However, the diffusion refinement is performed as a separate stage and transformed domain, and multi-step sampling brings non-trivial inference latency.
In this paper, we embed SD priors into the unfolding iterations for measurement-consistent refinement and preserve the native sRGB domain via an HSI–sRGB mapping, enabling efficient one-step diffusion for real-world CASSI reconstruction.

\vspace{-12pt}
\section{Methods}
\label{sec:methods}

\subsection{Preliminary of an Ideal CASSI System}
Let the clean HSI be $\mathcal{X}\in\mathbb{R}^{H\times W\times L}$ with spatial size $H\times W$ and $L$ spectral channels. 
The ideal coded mask $\mathbf{M}\in\mathbb{R}^{H\times W}$ modulates each band via a Hadamard product: $\mathcal{X}^{\text{mod}}(\cdot,\cdot,\ell)=\mathcal{X}(\cdot,\cdot,\ell)\odot\mathbf{M},\ \ell=1,\dots,L.$
A dispersive element shears the modulated cube along the column axis.
We write the per-band lateral shift as $\Delta_\ell=\Delta(\lambda_\ell-\lambda_0)$ relative to a reference wavelength $\lambda_0$, and use a linear shift operator $\mathsf{T}_{\Delta_\ell}$ acting on images: $\widetilde{\mathcal{X}}(\cdot,\cdot,\ell)=\mathsf{T}_{\Delta_\ell}\!\big(\mathcal{X}^{\mathrm{mod}}(\cdot,\cdot,\ell)\big),\ \ell=1,\dots,L.$
$\mathsf{T}_{\Delta_\ell}$ shifts along the dispersion direction by $\Delta_\ell$ pixels. 
The 2D detector integrates the dispersed bands into one spectral compression with additive measurement noise: $\mathbf{Y} \;=\; \sum_{\ell=1}^{L}\widetilde{\mathcal{X}}(\cdot,\cdot,\ell)\;+\;\mathbf{N},$ where $\mathbf{Y}\in\mathbb{R}^{H\times (W+L-1)}$ and $\mathbf{N}$ models sensor perturbations.
For algebraic convenience, we define the shifted mask and HSI as $\mathbf{M}_\ell=\mathsf{T}_{\Delta_\ell}(\mathbf{M})$ and $\mathbf{X}_\ell=\mathsf{T}_{\Delta_\ell}\big(\mathcal{X}(\cdot,\cdot,\ell)\big)$. Therefore, the existing imaging model can be formulated as:
{
\vspace{-6pt}
\begin{equation}
\mathbf{Y} \;=\; \sum_{\ell=1}^{L}\big(\mathbf{X}_\ell\odot \mathbf{M}_\ell\big)\;+\;\mathbf{N}.
\label{pipeline_ideal}
\end{equation}
\vspace{-8pt}
}

\vspace{-10pt}
\subsection{Synthetic Real-world CASSI Pipeline}
\vspace{-4pt}
\label{RealSCI}
Instead of merely injecting shot noise in Fig.~\ref{image_process_all}(a),
we model a real CASSI system using a physically grounded operator chain in Fig.~\ref{image_process_all}(b).
This unified mapping jointly accounts for optical blur, mask imperfections, geometric misalignment, and noises with quantization, thereby reducing the Simu-to-Real gap.
In specific, our synthetic degradation pipeline is formulated as Equation \eqref{eq:Freal}, mapping to Algorithm~\ref{alg:realsci_pipeline}:
{
\vspace{-8pt}
\begin{equation}
\label{eq:Freal}
\begin{aligned}
\mathbf{Y}
&=
\mathcal{Q}\!\left(
\sum_{\ell=1}^{L}
\big(
\textcolor{blue}{\mathbf{X}^{d}_\ell}
\odot
\textcolor{blue}{\mathbf{M}^{d}_\ell}
\big)
+
\mathbf{N}_{\mathrm{shot}}
+
\textcolor{blue}{\mathbf{N}_{\mathrm{sys}}}
\right), \\
\mathbf{X}^{d}_\ell
&=
\textcolor{blue}{\mathsf{T}_{\Delta_\ell+\varepsilon_\ell}}
\!\left(
\textcolor{blue}{\mathcal{G}_{\mathbf{h}}}\big(
\mathcal{X}(\cdot,\cdot,\ell)
\big)
\right), 
\mathbf{M}^{d}_\ell
=
\textcolor{blue}{\mathsf{T}_{\Delta_\ell+\varepsilon_\ell}}
\!\left(
\textcolor{blue}{\mathbf{M}^{d}}
\right).
\end{aligned}
\end{equation}
\vspace{-6pt}
}

Here, $\mathcal{G}_{\mathbf{h}}$ denotes optical blur governed by the PSF $\mathbf{h}$.
$\mathbf{M}^{d}$ represents the degraded coded mask accounting for edge softening,
non-uniform transmittance, and spectral-response variations.
Furthermore, $\mathbf{M}^{d}_\ell$ denotes the band-wise degraded mask.
$\mathsf{T}_{\Delta_\ell+\varepsilon_\ell}$ models spectral shearing with a slight geometric misalignment $\varepsilon_\ell$.
The total noise is decomposed into photon-shot noise $\mathbf{N}_{\mathrm{shot}}$
and system noise $\mathbf{N}_{\mathrm{sys}}$.
Finally, $\mathcal{Q}(\cdot)$ represents the sensor quantization process.
The \textcolor{blue}{colored terms} correspond to our simulated real-world degradations absent in the existing benchmark in Equation \ref{pipeline_ideal}.
As shown in Fig.~\ref{image_process_all}(c), PSF blur widens sheared fringes and lowers edge contrast,
mask degradation causes uneven stripe energy and local banding, and the noise terms dominate
low-signal fluctuations. The composite result closely matches real measurements,
effectively bridging the Simu-to-Real gap.
Furthermore, we conduct a RealCASSI-Benchmark based on the former pipeline for simulated real-world CASSI reconstruction evaluation with a setting configure in Experiment.



\vspace{-0.5em}
\begin{algorithm}[!ht]
\caption{Synthetic Real-world CASSI Pipeline}
\label{alg:realsci_pipeline}

\begin{algorithmic}[1]

\REQUIRE Clean HSI $\mathcal{X}$; Ideal mask $\mathbf{M}$; Parameters 
$\Theta=\{\mathbf{h},\Delta,\boldsymbol{\varepsilon},\Theta_{\mathrm{mask}},\Theta_{\mathrm{noise}},\Theta_{\mathrm{sensor}}\}$

\ENSURE Digital measurement $\mathbf{Y}$

\STATE $\mathbf{M}^{d} \leftarrow \textsc{DegradeMask}(\mathbf{M};\Theta_{\mathrm{mask}})$
\COMMENT{Mask degradation}

\STATE $\mathcal{X}_{b} \leftarrow \mathcal{G}_{\mathbf{h}}(\mathcal{X})$
\COMMENT{Optical blur via PSF}

\STATE $\mathbf{Z} \leftarrow 
\mathcal{T}_{\Delta+\boldsymbol{\varepsilon}}(\mathcal{X}_{b})
\odot \mathbf{M}^{d}$
\COMMENT{shear \& intergration}

\STATE $\mathbf{Y} \leftarrow 
\sum_{\ell=1}^{L} \mathbf{Z}(\cdot,\cdot,\ell)$
\COMMENT{Band integration on detector}

\STATE $\mathbf{Y} \leftarrow 
\mathcal{Q}\!\big(
\mathbf{Y}
+
\mathbf{N}_{\mathrm{shot}}(\mathbf{Y})
+
\mathbf{N}_{\mathrm{sys}}
\big)$
\COMMENT{Photon-shot, system noise, and quantization}

\end{algorithmic}
\end{algorithm}
\vspace{-0.5em}

\begin{figure*}[!t]
	\centering
	\includegraphics[width=0.85\textwidth]{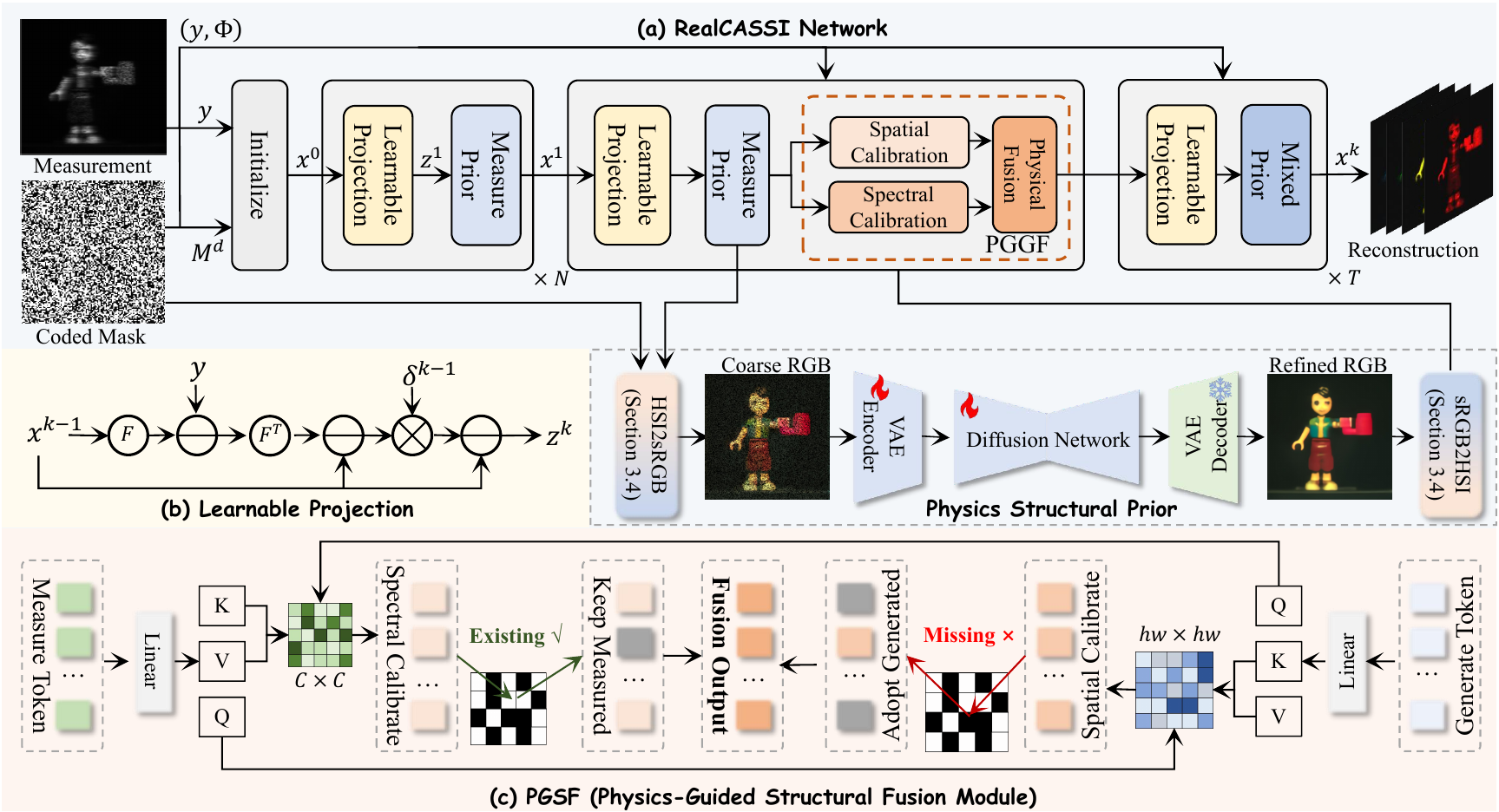}%
    \vspace{-0.2cm}
	\caption{ \textbf{Overview of RealCASSI:} a physics-guided generative unfolding framework that jointly models measurement prior and physics structural prior with a learnable projection. The physical coded mask adaptively balances their contributions during reconstruction via PGSF, which preserves spectral accuracy from the measurement prior while enhancing spatial details through the physics structural prior.}
	\label{framework}
    \vspace{-16pt}
\end{figure*}

\subsection{Overall Framework of RealCASSI Network}

\textbf{Deep Unfolding Process.}  
To formulate the reconstruction problem in a compact algebraic form,
we vectorize the measurement and the HSI cube.
Accordingly, Eq.~\ref{eq:Freal} can be rewritten as a composite degradation operator: 
\vspace{-6pt}
\begin{equation}
\mathbf{y} = \mathcal{F}_{\mathrm{real},\psi}(\mathbf{x};M^{d}) + \mathbf{n}_{mix},
\vspace{-6pt}
\end{equation}
where $\mathcal{F}_{\mathrm{real},\psi}$ represents the former pipeline, $M^{d}$ denotes the degraded coded mask in the imaging system, and $\mathbf{n}_{mix}$ are the mixed noise. Next, we define the reconstruction task as a unified inverse problem:
\vspace{-8pt}
\begin{equation}
\min_{\mathbf{x}}
\frac{1}{2}\big\|
\mathbf{y}-\mathcal{F}_{\mathrm{real},\psi}(\mathbf{x};M^{d})
\big\|_2^2
+\lambda_1\mathcal{R}_{\text{meas}}(\mathbf{x})
+\lambda_2\mathcal{R}_{\text{phy}}(\mathbf{x}).
\label{eq:realsci_unified}
\vspace{-8pt}
\end{equation}
Then, the optimization is solved in an alternating manner:
{
\setlength{\abovedisplayskip}{2pt}
\setlength{\belowdisplayskip}{2pt}
\setlength{\abovedisplayshortskip}{2pt}
\setlength{\belowdisplayshortskip}{2pt}
\begin{equation}
\begin{aligned}
\mathbf{x}^{(k+1)} &=
\mathbf{v}^{(k)}+
\underbrace{\mathcal{F}_{\mathrm{real},\psi}^{\top}
\big(\mathbf{y}-\mathcal{F}_{\mathrm{real},\psi}(\mathbf{v}^{(k)};M^{d})\big)}_{\text{Learnable Projection}},\\
\mathbf{v}^{(k+1)} &=
\underbrace{\operatorname{prox}_{\lambda_1\mathcal{R}_{\text{meas}}+\lambda_2\mathcal{R}_{\text{phy}}}
\big(\mathbf{x}^{(k+1)}\big)}_{\text{Mixed Prior Proximal}},
\end{aligned}
\label{eq:realsci_alt}
\end{equation}
}
where $\mathcal{R}_{\text{meas}}$ enforces physics-guided measurement consistency and $\mathcal{R}_{\text{phy}}$ is a diffusion-based structural prior to compensate for imaging-induced degradation.

\noindent{\textbf{Framework Implement.}} 
As shown in Fig.~\ref{framework}, RealCASSI unfolds the reconstruction into multiple stages, each alternating between a learnable projection module and a prior-mapping module. 
Early stages rely mainly on the measurement prior $\mathcal{R}_{\text{meas}}$ to recover coarse structures. 
In the mid stages, the diffusion-based physics structural prior $\mathcal{R}_{\text{phy}}$ is gradually introduced to enhance fine spatial details. 
The final stages adopt a mixed prior mapping to adaptively fuse both priors, balancing measurement fidelity with structural characteristics. This stage-wise scheduling mitigates early artifacts and improves efficiency.
While stage-wise unfolding provides a coarse-to-fine process, it does not inherently ensure monotonic structural improvement under complex real-world degradations. 
Intermediate predictions may still suffer from distortions that propagate across stages.
Motivated by Direct Preference Optimization~\cite{rafailov2023DPONips}, we introduce Unfolding-guided Perceptual Optimization (\textbf{UPO}) to impose preference-based consistency along the unfolding trajectory.
In detail, a preference-ordered sequence with the intermediate outputs acts as negatives, Groundtruth as the positive sample, and the final-stage prediction is used as the scoring anchor. 
UPO maximizes the probability that the final output is perceptually closer to the positive sample than to any negative ones, thereby enforcing progressive reconstruction refinement.
Besides, the learnable projection in Fig.\ref{framework}(b) is implemented using two cascaded residual blocks with depthwise and pointwise convolutions followed by GeLU activations. The measurement prior and mixed prior modules adopt a UNet equipped with SSRB extraction blocks\cite{zhang2024SSRCVPR}. 
The physics structural prior $\mathcal{R}_{\text{phy}}$ and the PGSF interaction module are detailed below.

\begin{table*}[!t]
  \centering
  \caption{Reconstruction results of PSNR in dB (top, $\uparrow$), SSIM (middle, $\uparrow$), and SAM in $^\circ$ (bottom, $\downarrow$) on 10 testing scenes of RealCASSI-Benchmark. The best and second-best results are highlighted with \cellcolor{mypink}\textcolor{red}{red/pink} and \cellcolor{mycyan}\textcolor{blue}{blue/cyan}, respectively.}
  \vspace{-4pt}
  \renewcommand\arraystretch{1.05}
  \resizebox{\linewidth}{!}{
    \begin{tabular}{c|c|c|cccccccccc|c}
    \toprule[1.5pt]
    Method & Reference & Category & 0 & 1 & 2 & 3 & 4 & 5 & 6 & 7 & 8 & 9 & \textbf{Average} \\
    \midrule

\multirow{3}{*}{\makecell[c]{TSA-Net~\cite{meng2020TSANetECCV}}} & \multirow{3}{*}{ECCV2020} & \multirow{3}{*}{End-to-End} & 28.654 & 26.399 & 27.461 & 34.810 & 24.639 & 27.290 & 23.459 & 27.000 & 24.795 & 25.198 & 26.971 \\
& & & 0.805 & 0.762 & 0.819 & 0.922 & 0.716 & 0.839 & 0.687 & 0.837 & 0.780 & 0.742 & 0.791 \\
& & & 12.065 & 14.705 & 10.455 & 9.225 & 15.178 & 11.724 & 14.000 & 12.396 & 16.430 & 9.623 & 12.580 \\

\multirow{3}{*}{\makecell[c]{CST~\cite{cai2022coarse}}} & \multirow{3}{*}{ECCV2022} & \multirow{3}{*}{End-to-End} & 32.085 & 31.205 & 30.430 & 36.598 & 28.166 & 30.491 & 26.684 & 30.551 & 31.375 & 27.246 & 30.640 \\
& & & 0.887 & 0.878 & 0.892 & 0.962 & 0.817 & 0.899 & 0.794 & 0.906 & 0.918 & \cellcolor{mycyan}\textcolor{blue}{0.816} & 0.881 \\
& & & 10.371 & 10.056 & 10.977 & 15.796 & 9.828 & 14.054 & 10.425 & 13.719 & 12.198 & 11.562 & 11.899 \\

\multirow{3}{*}{\makecell[c]{DAUHST~\cite{cai2022DAUNetNips}}} & \multirow{3}{*}{NeurIPS2022} & \multirow{3}{*}{Deep Unfolding} & \cellcolor{mycyan}\textcolor{blue}{32.620} & 31.412 & 30.185 & 35.831 & 28.528 & \cellcolor{mycyan}\textcolor{blue}{30.975} & 27.493 & \cellcolor{mycyan}\textcolor{blue}{30.713} & \cellcolor{mycyan}\textcolor{blue}{31.987} & 27.079 & 30.682 \\
& & & \cellcolor{mypink}\textcolor{red}{0.902} & 0.886 & 0.888 & 0.964 & 0.840 & 0.904 & 0.819 & \cellcolor{mycyan}\textcolor{blue}{0.918} & 0.933 & 0.808 & 0.886 \\
& & & \cellcolor{mycyan}\textcolor{blue}{9.060} & 9.223 & 8.419 & 7.191 & 8.734 & 9.392 & 9.644 & 9.958 & 7.878 & 9.561 & 8.906 \\

\multirow{3}{*}{\makecell[c]{PADUT~\cite{li2023PADUTICCV}}} & \multirow{3}{*}{ICCV2023} & \multirow{3}{*}{Deep Unfolding} & 32.342 & 31.241 & 30.138 & 36.338 & 28.102 & 30.860 & 27.158 & 30.475 & 31.863 & 26.730 & 30.525 \\
& & & 0.894 & 0.883 & 0.893 & \cellcolor{mycyan}\textcolor{blue}{0.965} & 0.825 & 0.905 & 0.805 & 0.911 & 0.931 & 0.796 & 0.881 \\
& & & 9.298 & 9.108 & \cellcolor{mycyan}\textcolor{blue}{7.808} & \cellcolor{mycyan}\textcolor{blue}{6.865} & 9.643 & 9.942 & 10.038 & 10.312 & 8.828 & 9.309 & 9.115 \\

\multirow{3}{*}{\makecell[c]{RDLUF~\cite{dong2023RDLUF}}} & \multirow{3}{*}{CVPR2023} & \multirow{3}{*}{Deep Unfolding} & 32.483 & 31.400 & 29.792 & 34.911 & 28.491 & 30.961 & \cellcolor{mycyan}\textcolor{blue}{27.688} & 30.491 & 31.673 & 27.093 & 30.498 \\
& & & \cellcolor{mypink}\textcolor{red}{0.902} & 0.883 & 0.887 & 0.959 & 0.830 & 0.904 & 0.820 & 0.913 & 0.935 & 0.812 & 0.884 \\
& & & 9.229 & 9.310 & 8.276 & 8.803 & 8.946 & 9.665 & \cellcolor{mycyan}\textcolor{blue}{9.265} & 11.205 & 9.254 & 9.166 & 9.312 \\

\multirow{3}{*}{\makecell[c]{DPU~\cite{zhang2024dpuCVPR}}} & \multirow{3}{*}{CVPR2024} & \multirow{3}{*}{Deep Unfolding} & 32.193 & 31.232 & 29.580 & 35.183 & 28.042 & 30.699 & 27.262 & \cellcolor{mypink}\textcolor{red}{30.787} & 31.700 & 26.673 & 30.335 \\
& & & \cellcolor{mycyan}\textcolor{blue}{0.897} & 0.881 & 0.882 & 0.961 & 0.822 & 0.902 & 0.812 & \cellcolor{mypink}\textcolor{red}{0.919} & 0.935 & 0.793 & 0.880 \\
& & & \cellcolor{mypink}\textcolor{red}{8.788} & \cellcolor{mypink}\textcolor{red}{8.634} & 7.945 & \cellcolor{mycyan}\textcolor{blue}{6.181} & \cellcolor{mycyan}\textcolor{blue}{8.587} & 8.358 & 9.454 & 9.038 & \cellcolor{mypink}\textcolor{red}{7.483} & 10.008 & \cellcolor{mycyan}\textcolor{blue}{8.448} \\

\multirow{3}{*}{\makecell[c]{SSR~\cite{zhang2024SSRCVPR}}} & \multirow{3}{*}{CVPR2024} & \multirow{3}{*}{Deep Unfolding} & \cellcolor{mypink}\textcolor{red}{32.699} & \cellcolor{mycyan}\textcolor{blue}{31.712} & 30.512 & 35.868 & 28.451 & 30.892 & 27.651 & 30.683 & 32.086 & 26.878 & 30.743 \\
& & & \cellcolor{mypink}\textcolor{red}{0.902} & \cellcolor{mycyan}\textcolor{blue}{0.890} & \cellcolor{mycyan}\textcolor{blue}{0.897} & \cellcolor{mycyan}\textcolor{blue}{0.966} & \cellcolor{mycyan}\textcolor{blue}{0.841} & 0.901 & \cellcolor{mycyan}\textcolor{blue}{0.826} & 0.915 & \cellcolor{mypink}\textcolor{red}{0.937} & 0.791 & \cellcolor{mycyan}\textcolor{blue}{0.887} \\
& & & 9.887 & 9.158 & 8.657 & 6.643 & 9.935 & \cellcolor{mycyan}\textcolor{blue}{8.254} & 10.138 & \cellcolor{mypink}\textcolor{red}{8.738} & 8.060 & 10.827 & 9.030 \\

\multirow{3}{*}{\makecell[c]{LADE-DUN~\cite{wu2024LADEECCV}}} & \multirow{3}{*}{ECCV2024} & \multirow{3}{*}{Diffusion} & 32.530 & 31.509 & 30.703 & 35.932 & 28.322 & 30.809 & 27.175 & 30.440 & \cellcolor{mycyan}\textcolor{blue}{32.130} & 27.039 & 30.659 \\
& & & 0.892 & 0.888 & \cellcolor{mycyan}\textcolor{blue}{0.897} & 0.962 & 0.829 & \cellcolor{mycyan}\textcolor{blue}{0.907} & 0.808 & 0.908 & 0.933 & 0.810 & 0.884 \\
& & & 9.212 & \cellcolor{mycyan}\textcolor{blue}{8.783} & 7.878 & 8.943 & 8.822 & 9.777 & 9.912 & 9.838 & 8.449 & \cellcolor{mycyan}\textcolor{blue}{9.115} & 9.073 \\

\multirow{3}{*}{\makecell[c]{PSRSCI~\cite{zeng2025spectralICLR}}} & \multirow{3}{*}{ICLR2025} & \multirow{3}{*}{Diffusion} & 32.534 & 31.303 & \cellcolor{mycyan}\textcolor{blue}{30.891} & \cellcolor{mycyan}\textcolor{blue}{36.617} & \cellcolor{mypink}\textcolor{red}{29.077} & 30.941 & 27.395 & 30.321 & 31.683 & \cellcolor{mypink}\textcolor{red}{27.923} & \cellcolor{mycyan}\textcolor{blue}{30.868} \\
& & & 0.882 & 0.863 & 0.886 & 0.947 & 0.835 & 0.883 & 0.802 & 0.888 & 0.907 & \cellcolor{mycyan}\textcolor{blue}{0.816} & 0.871 \\
& & & 10.717 & 12.648 & 12.491 & 19.731 & 11.306 & 18.138 & 10.636 & 18.323 & 16.028 & 14.419 & 14.444 \\

\midrule
\multirow{3}{*}{\textbf{RealCASSI}} & \multirow{3}{*}{\textbf{Ours}} & \multirow{3}{*}{Diffusion} & 32.370 & \cellcolor{mypink}\textcolor{red}{31.801} & \cellcolor{mypink}\textcolor{red}{32.365} & \cellcolor{mypink}\textcolor{red}{39.739} & \cellcolor{mycyan}\textcolor{blue}{28.668} & \cellcolor{mypink}\textcolor{red}{31.193} & \cellcolor{mypink}\textcolor{red}{27.734} & 29.618 & \cellcolor{mypink}\textcolor{red}{32.319} & \cellcolor{mycyan}\textcolor{blue}{27.902} & \cellcolor{mypink}\textcolor{red}{31.371} \\
& & & 0.887 & \cellcolor{mypink}\textcolor{red}{0.891} & \cellcolor{mypink}\textcolor{red}{0.923} & \cellcolor{mypink}\textcolor{red}{0.980} & \cellcolor{mypink}\textcolor{red}{0.853} & \cellcolor{mypink}\textcolor{red}{0.918} & \cellcolor{mypink}\textcolor{red}{0.839} & 0.910 & \cellcolor{mycyan}\textcolor{blue}{0.936} & \cellcolor{mypink}\textcolor{red}{0.836} & \cellcolor{mypink}\textcolor{red}{0.897} \\
& & & \cellcolor{mycyan}\textcolor{blue}{8.829} & 9.294 & \cellcolor{mypink}\textcolor{red}{6.779} & \cellcolor{mypink}\textcolor{red}{5.874} & \cellcolor{mypink}\textcolor{red}{7.288} & \cellcolor{mypink}\textcolor{red}{7.286} & \cellcolor{mypink}\textcolor{red}{8.803} & \cellcolor{mycyan}\textcolor{blue}{9.034} & \cellcolor{mycyan}\textcolor{blue}{7.594} & \cellcolor{mypink}\textcolor{red}{7.566} & \cellcolor{mypink}\textcolor{red}{7.835} \\

    \bottomrule[1.5pt]
    \end{tabular}
  }
  \label{tab:com_results}
  \vspace{-12pt}
\end{table*}

\vspace{-8pt}
\subsection{Physics Structural Prior}
\vspace{-4pt}
\label{physics_prior}
\noindent\textbf{Overall Flow.} 
The physics structural prior $\mathcal{R}_{\text{phy}}$ flow consists of a pre-trained VAE encoder $E_{\theta}$, a diffusion network $\epsilon_{\theta}$, and a VAE decoder $D_{\theta}$. 
We incorporate trainable Low-Rank Adaptation (LoRA) layers~\cite{rombach2022LoRACVPR} into both $E_{\theta}$ and $\epsilon_{\theta}$  through a one-step optimization. 
$E_{\theta}$ extracts latent representations from reprojected sRGB from the reconstructed HSI via the HSI2sRGB; 
$\epsilon_{\theta}$ jointly refines structural details in the latent space;
$D_{\theta}$ reconstructs the targeted sRGB and then mapped to targeted HSI via the sRGB2HSI. 
Given the latent representation $z_t$, we estimate the clean latent variable $\hat{z}_h$ directly using the predicted noise: $\hat{z}_h = \frac{z_t - \sqrt{1 - \bar{\alpha}_t}\,\hat{\epsilon}}{\sqrt{\bar{\alpha}_t}}, 
    \quad \hat{\epsilon} = \epsilon_{\theta}(z_t, c, t),$
where $\hat{\epsilon}$ denotes the predicted noise and timestep $t$ is fixed during experiment.

\noindent\textbf{HSI2sRGB and sRGB2HSI.} 
Since conventional VAE trained in the sRGB domain cannot directly encode or decode HSI, 
we design a mathematically HSI2sRGB module based on colorimetric principles.
Specifically, we construct a spectral response matrix $\mathbf{S}\in\mathbb{R}^{L\times 3}$ that maps from HSI to sRGB space under the D65 illuminant. 
The matrix $\mathbf{S}_{L\times3}$ is computed as: $\mathbf{S} = \operatorname{diag}(\mathbf{E}_{\lambda} k \Delta\lambda)\,\mathbf{C}_{\lambda}\mathbf{Z}^{\top},$
where $\mathbf{C}_{\lambda}\in\mathbb{R}^{L\times 3}$ denotes the CIE~1931 color matching functions,
$\mathbf{Z}\in\mathbb{R}^{3\times 3}$ is the canonical XYZ-to-sRGB transformation matrix,
$\mathbf{E}_{\lambda}\in\mathbb{R}^{L}$ is the D65 spectral power distribution,
$k$ is a normalization coefficient ensuring unit luminance,
and $\Delta\lambda$ is the wavelength sampling interval.
Then, given an HSI $\mathcal{X} \in \mathbb{R}^{H \times W \times L}$, 
we obtain sRGB image $\mathcal{X}^{rgb}$ via: $\mathcal{X}^{rgb} = \mathcal{X} \mathbf{S}.$
We further apply adaptive exposure adjustment to balance brightness, followed by the standard gamma correction to produce the reprojected sRGB. 
This physical conversion enables the diffusion model to operate in sRGB domain while preserving the spectral fidelity.
Since $\mathbf{S}$ is non-invertible, we adopt a lightweight convolution combination to learn its inverse mapping, enabling nonlinear sRGB2HSI reconstruction. 
Finally, the recovered HSI is then injected into the main unfolding flow through PGSF, serving as a physics structural prior to guide subsequent stages.

\vspace{-8pt}
\subsection{Physics-Guided Structural Fusion (PGSF)}
\vspace{-4pt}
To effectively combine the two priors in Eq.~\eqref{eq:realsci_unified}, we design a PGSF module in Fig. \ref{framework}(e) that establishes a bidirectional interaction between  $\mathcal{R}_{\text{meas}}$ and $\mathcal{R}_{\text{phy}}$.
The goal is to leverage $\mathcal{R}_{\text{meas}}$ for its spectral fidelity and $\mathcal{R}_{\text{phy}}$ for its spatial expressiveness, while performing physics-aware fusion.

\noindent{\textbf{Spectral Calibration from $\mathcal{R}_{\text{meas}}$ to $\mathcal{R}_{\text{phy}}$.}}
Given $\mathcal{X}_{\text{meas}}, \mathcal{X}_{\text{phy}} \in \mathbb{R}^{ H \times W \times L}$,
the spectral calibration path transfers the spectral consistency of 
$\mathcal{R}_{\text{meas}}$ into $\mathcal{R}_{\text{phy}}$.
In detail, query and key pairs are derived from $\mathcal{X}_{\text{meas}}$ to formulate  $\mathbf{A}_{\text{spe}} \in \mathbb{R}^{L \times L}$, containing the spectral-wise correlation.
Then, values from $\mathcal{X}_{\text{phy}}$ with the former $\mathbf{A}_{\text{spe}}$ to output the spectral calibrated feature $\mathcal{X}_{\text{Spe}}^{\prime}$.

\noindent{\textbf{Spatial Calibration from $\mathcal{R}_{\text{phy}}$ to $\mathcal{R}_{\text{meas}}$.}}
In contrast, the spatial correction path injects structural priors from $\mathcal{R}_{\text{phy}}$ into $\mathcal{R}_{\text{meas}}$. 
Local spatial windows are used to model pixel-level dependencies via cross-attention, 
where queries and keys come from $\mathcal{X}_{\text{gen}}$ and values from $\mathcal{X}_{\text{phys}}$, producing the refined feature $\mathcal{X}_{\text{Spa}}^{\prime}$. 
This operation enhances geometric and textural fidelity, especially in regions degraded by spectral dispersion or optical blur.

\noindent{\textbf{Physical Mask-guided Fusion.}}
Given the degraded mask $M^{d}$, 
we define its normalized form $\hat{\mathbf{M}}\!\in[0,1]^{H\times W}$ 
to adaptively weight the contribution of the two priors:
$\mathcal{X}_{\text{fus}}^{\prime}
=\hat{\mathbf{M}}\odot\mathcal{X}_{\text{Spa}}
+(\mathbf{I}-\hat{\mathbf{M}})\odot\mathcal{X}_{\text{Spe}}.$
Regions with stronger mask intensity 
receive greater reliance on $\mathcal{R}_{\text{phys}}$ for perceptual restoration, 
while weaker-coded regions rely more on $\mathcal{R}_{\text{meas}}$ for physically consistent reconstruction.
Then, the fused features are further refined by windowed self-attention and a feed-forward block.
Finally, PGSF aggregates all calibrated components.
Thus, $\mathcal{R}_{\text{meas}}$ and $\mathcal{R}_{\text{phy}}$ is unified 
into a proximal operator in Eq.~\eqref{eq:realsci_alt} by our PGSF.

\begin{table*}[!t]
\centering
\caption{
Additional results in both indoor and outdoor scenes. Spectral Angle Mapper (SAM) quantifies
spectral fidelity. 
}
\label{benchmark_valid_other}
\vspace{-1.2em}

{\scriptsize
\renewcommand{\arraystretch}{1}
\setlength{\tabcolsep}{1.2pt}

\resizebox{\textwidth}{!}{%
\begin{tabular}{l|ccc|ccc|ccc|ccc|ccc|ccc|ccc|ccc|ccc|ccc}

\toprule

\multirow{2}{*}{Average Performance}
& \multicolumn{3}{c|}{TSA-Net}
& \multicolumn{3}{c|}{CST}
& \multicolumn{3}{c|}{DAUHST}
& \multicolumn{3}{c|}{PADUT}
& \multicolumn{3}{c|}{RDLUF}
& \multicolumn{3}{c|}{DPU}
& \multicolumn{3}{c|}{SSR}
& \multicolumn{3}{c|}{LADE-DUN}
& \multicolumn{3}{c|}{PSRSCI}
& \multicolumn{3}{c}{RealCASSI (\textbf{Ours})} \\

\cmidrule(lr){2-4}
\cmidrule(lr){5-7}
\cmidrule(lr){8-10}
\cmidrule(lr){11-13}
\cmidrule(lr){14-16}
\cmidrule(lr){17-19}
\cmidrule(lr){20-22}
\cmidrule(lr){23-25}
\cmidrule(lr){26-28}
\cmidrule(lr){29-31}

& PSNR$\uparrow$ & SSIM$\uparrow$ & SAM$\downarrow$
& PSNR$\uparrow$ & SSIM$\uparrow$ & SAM$\downarrow$
& PSNR$\uparrow$ & SSIM$\uparrow$ & SAM$\downarrow$
& PSNR$\uparrow$ & SSIM$\uparrow$ & SAM$\downarrow$
& PSNR$\uparrow$ & SSIM$\uparrow$ & SAM$\downarrow$
& PSNR$\uparrow$ & SSIM$\uparrow$ & SAM$\downarrow$
& PSNR$\uparrow$ & SSIM$\uparrow$ & SAM$\downarrow$
& PSNR$\uparrow$ & SSIM$\uparrow$ & SAM$\downarrow$
& PSNR$\uparrow$ & SSIM$\uparrow$ & SAM$\downarrow$
& PSNR$\uparrow$ & SSIM$\uparrow$ & SAM$\downarrow$ \\

\midrule

ICVL (50 imgs)
& 26.755 & 0.843 & 8.087
& 26.656 & 0.872 & 5.826
& 27.474 & 0.876 & 5.629
& 27.323 & 0.877 & 5.506
& \cellcolor{mycyan}\textcolor{blue}{27.971}
& 0.869
& 5.941
& 27.850
& \cellcolor{mycyan}\textcolor{blue}{0.884}
& \cellcolor{mycyan}\textcolor{blue}{5.357}
& 27.826 & 0.874 & 5.908
& 27.880 & 0.881 & 5.523
& 27.844 & 0.881 & 5.442
& \cellcolor{mypink}\textcolor{red}{28.240}
& \cellcolor{mypink}\textcolor{red}{0.887}
& \cellcolor{mypink}\textcolor{red}{5.021} \\

Harvard (20 imgs)
& 26.959 & 0.773 & 15.785
& 27.880 & 0.788 & 13.340
& 28.102 & 0.799 & 13.081
& \cellcolor{mycyan}\textcolor{blue}{28.436}
& 0.809
& 13.051
& 28.369 & 0.780 & 13.528
& 28.402 & 0.789 & 13.655
& 28.387 & 0.795 & 13.975
& 28.375
& \cellcolor{mycyan}\textcolor{blue}{0.812}
& 12.988
& 28.418
& 0.809
& \cellcolor{mycyan}\textcolor{blue}{12.756}
& \cellcolor{mypink}\textcolor{red}{28.954}
& \cellcolor{mypink}\textcolor{red}{0.822}
& \cellcolor{mypink}\textcolor{red}{12.119} \\

NTIRE (10 imgs)
& 23.090 & 0.662 & 13.229
& 23.890 & 0.717 & 9.531
& 24.494 & 0.720 & 9.274
& 24.342 & 0.724 & 9.195
& 24.549 & 0.702 & 9.781
& 24.400 & 0.700 & 9.595
& \cellcolor{mycyan}\textcolor{blue}{24.594}
& 0.695
& 10.420
& 24.351 & 0.722 & 9.398
& 24.557
& \cellcolor{mycyan}\textcolor{blue}{0.725}
& \cellcolor{mycyan}\textcolor{blue}{9.107}
& \cellcolor{mypink}\textcolor{red}{24.695}
& \cellcolor{mypink}\textcolor{red}{0.735}
& \cellcolor{mypink}\textcolor{red}{9.065} \\

\bottomrule
\end{tabular}%
}
}
\vspace{-12pt}
\end{table*}

\begin{figure*}[!t]
    \centering

    \begin{minipage}[t]{0.49\linewidth}
        \vspace{0pt}
        \centering
        \includegraphics[width=\linewidth]
        {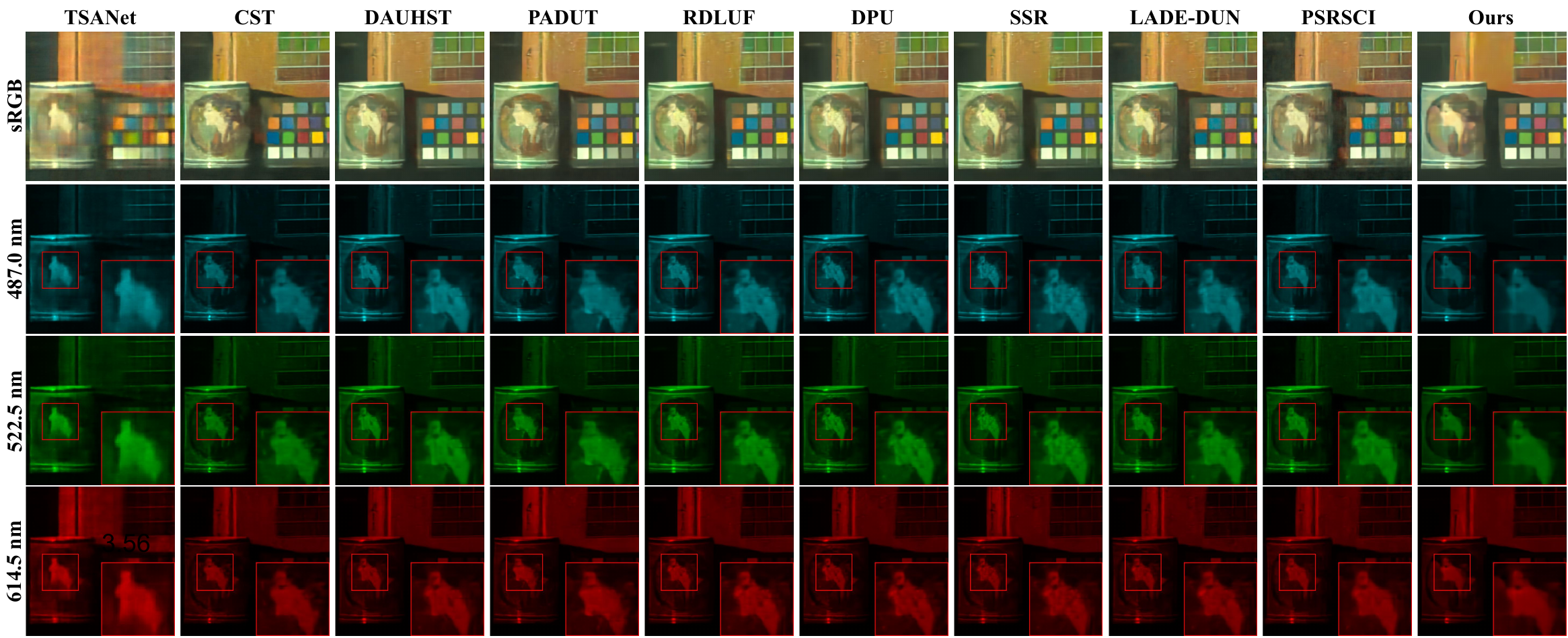}

        \vspace{-4pt}
        \textbf{(a)}
    \end{minipage}
    \hfill
    \begin{minipage}[t]{0.49\linewidth}
        \vspace{0pt}
        \centering
        \includegraphics[width=\linewidth]
        {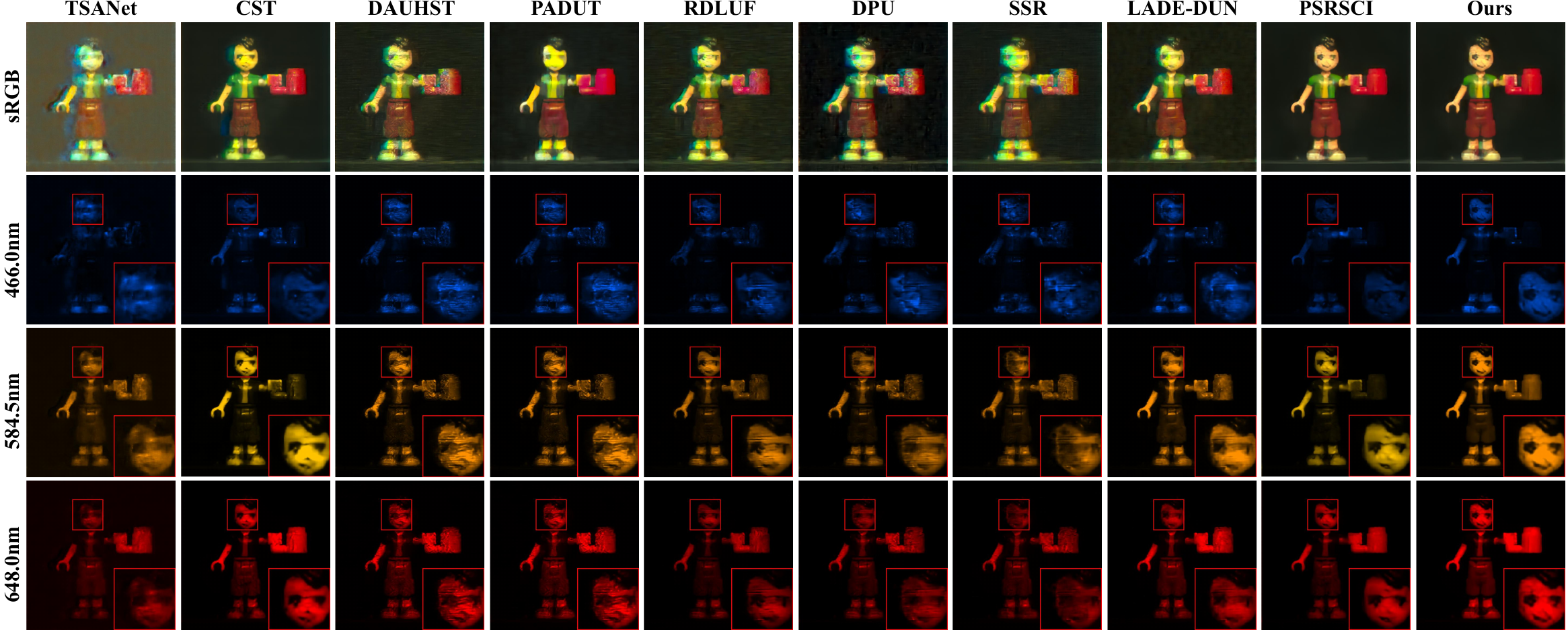}

        \vspace{-4pt}
        \textbf{(b)}
    \end{minipage}

    \vspace{-8pt}
    \caption{
        \textbf{Visual comparisons on simulated and real-world scenes.}
        \textbf{(a)} Reconstruction results on the RealCASSI-Benchmark, and three representative wavelength bands corresponding to blue, green, and red are visualized.
        \textbf{(b)} Reconstruction results on real-world scenes, including
        three representative wavelength bands and the corresponding sRGB
        projections.
    }
    \label{fig:vis_comparison_all}
    \vspace{-16pt}
\end{figure*}

\vspace{-12pt}
\section{Experiment}
\vspace{-8pt}
\label{sec:experiment}
\subsection{Settings}
\vspace{-4pt}
\label{benchmark}
\noindent{\textbf{Benchmark Construction.}}
Following the conventional practice, we adopt two public HSI datasets, CAVE\cite{park2007CAVEICCV} and KAIST\cite{choi2017KAISTACM}.
RealCASSI-Benchmark follows the same scene partition as the conventional benchmark, where we enlarge the cropping regions from $256$ to $512$ and then adopt our degradation pipeline.

\noindent{{\textbf{Degradation Parameters.}}
Different from conventional photography, CASSI follows a sophisticated imaging pipeline, including spectral modulation, coded‑aperture masking, and sensor detection. 
Noises and degradations accumulate sequentially during imaging, hindering quantitative evaluation of step‑wise modeling accuracy. 
We thus adopt a heuristic degradation modeling scheme based on imaging‑process analysis and empirical experience, whose effectiveness and accuracy is validated by real‑data reconstruction results.
In detail, the PSF blur $\mathcal{G}_{\mathbf{h}}$ is performed with a consistent Gaussian kernel with $\sigma = 1.0$.
Mask imperfections $\mathbf{M}^d$ include 0.2\,px edge softening and open/closed transmittance of 0.98/0.01. 
Chromatic dispersion follows a quadratic shift $\Delta x(\lambda)=0.005(\lambda-\lambda_0)^2$. 
Photon-shot noise $\mathbf{n}_{\mathrm{shot}}$ follows a Poisson distribution proportional to signal intensity, while the additional perturbations $\mathbf{n}_{\mathrm{sys}}$ are modeled by Gaussian with $\mathrm{std}=0.03$. 
Finally, quantization is applied to emulate sensor digitization and clipping. 
This configuration jointly models optical blur, mask defects, geometric misalignment, and noises, producing measurements consistent with real CASSI systems.
Although the PSF shows certain variation across spectral bands, we found that training with randomly varied PSFs provides better robustness and yields improved visual quality on real measurements. 
Therefore, during training, we introduce random perturbations to the degradation pipeline, sampling  $\sigma \in [0.2, 1.5]$ and  $\mathrm{std} \in [0, 0.05]$.
\textit{This strategy enhances the generalization capability in real‑world scenes and eliminates the need for precise degradation parameter estimation tailored to individual real‑world systems.}

\noindent{\textbf{Real Scenes.}}
To validate generalization to real optical systems, we further evaluate all methods on five real compressive measurements commonly used in the community ~\cite{meng2020TSANetECCV}, each with a spatial resolution of $660\times714$. 
Although full HSI from real-world scenes is failed to obtain, point spectra in several regions via a spectrometer are leveraged to evaluate the spectral-wise consistency.

\begin{table}[!t]
\vspace{-4pt}
\centering
\caption{NR-IQA metrics on \textit{Real} Data.}
\label{tab:nriqa_real}
\vspace{-8pt}

\renewcommand{\arraystretch}{1.3}
\resizebox{\columnwidth}{!}{%
\begin{tabular}{l|ccccccccc|c}
\hline
Metric
& TSANet
& CST
& DAUHST
& PADUT
& RDLUF
& DPU
& SSR
& LADE-DUN
& PSRSCI
& \textbf{Ours} \\
\hline

LIQE$\uparrow$
& 1.014
& \underline{1.056}
& 1.025
& 1.027
& 1.007
& 1.011
& 1.019
& \cellcolor{mycyan}\textcolor{blue}{1.029}
& 1.017
& \cellcolor{mypink}\textcolor{red}{1.180} \\

MUSIQ$\uparrow$
& 22.921
& \cellcolor{mycyan}\textcolor{blue}{31.381}
& 29.038
& \cellcolor{mypink}\textcolor{red}{31.479}
& 30.538
& 26.768
& 27.272
& 29.721
& 21.551
& \underline{31.159} \\

MANIQA$\uparrow$
& 0.212
& 0.266
& 0.269
& \cellcolor{mycyan}\textcolor{blue}{0.274}
& 0.236
& 0.240
& \underline{0.273}
& 0.262
& \cellcolor{mypink}\textcolor{red}{0.282}
& \cellcolor{mypink}\textcolor{red}{0.282} \\

CLIPIQA$\uparrow$
& 0.163
& 0.165
& \cellcolor{mycyan}\textcolor{blue}{0.194}
& 0.123
& 0.154
& \underline{0.188}
& 0.164
& 0.174
& \cellcolor{mypink}\textcolor{red}{0.205}
& 0.176 \\

\hline
\end{tabular}%
}
\vspace{-9pt}
\end{table}

\begin{table}[!t]
\vspace{-4pt}
\centering
\caption{Ablation on SD and UPO.}
\vspace{-8pt}
\label{abla_sd}

\renewcommand{\arraystretch}{1.0}
\resizebox{\columnwidth}{!}{%
\begin{tabular}{lcccc}
\hline
w/o
& PSNR ($\uparrow$)
& SSIM ($\uparrow$)
& Trainable Params (M)
& Infer Time (s) \\
\midrule

SD
& 29.270
& 0.862
& 2.89
& 0.56 \\

UPO
& \cellcolor{mycyan}\textcolor{blue}{30.632}
& \cellcolor{mycyan}\textcolor{blue}{0.881}
& 3.72
& 1.07 \\

\midrule

Ours
& \cellcolor{mypink}\textcolor{red}{31.371}
& \cellcolor{mypink}\textcolor{red}{0.897}
& 3.72
& 1.07 \\

\hline
\end{tabular}%
}
\vspace{-22pt}
\end{table}


\noindent{\textbf{Evaluation Metrics.}}
The Peak Signal-to-Noise Ratio (PSNR), the Structural Similarity Index Metric (SSIM), and the Spectral Angle Mapper(SAM) are adopted as the evaluation metrics.
MANIQA, LIQE, MUSIQ, and CLIPIQA~\cite{yang2022maniqa, zhang2023liqe}are leveraged to further verify the reconstruction quality in real scenes.

\noindent{\textbf{Evaluation Protocol Guidance.}
We evaluate RealCASSI from both spatial and spectral perspectives under simulated and real-world settings. For simulated data with full-reference HSIs, PSNR and SSIM assess overall reconstruction quality, while SAM measures spectral fidelity; cross-dataset and band-wise results further evaluate generalization. For real measurements without full-scene HSI ground truth, we combine unified sRGB reprojection and no-reference perceptual metrics for holistic quality, single-band reconstructions for wavelength-wise spatial consistency, and spectrometer measurements for point-wise spectral fidelity. 

\begin{table*}[!t]
  \centering

  \begin{minipage}[t]{0.42\textwidth}
    \centering
    \renewcommand\arraystretch{1.1}
    \captionof{table}{Ablation of PGSF.}
    \vspace{-0.3cm}
    \resizebox{\linewidth}{!}{
      \begin{tabular}{ccccccc}
        \hline
        \multicolumn{3}{c}{PGSF} & \multirow{2}[0]{*}{PSNR($\uparrow$)} & \multirow{2}[0]{*}{SSIM($\uparrow$)} & \multirow{2}[0]{*}{\makecell[c]{Trainable\\Params (M)}} & \multirow{2}[0]{*}{FLOPs(G)} \\
        SpeCa & SpaCa & PF & & & & \\
        \midrule
        \XSolidBrush & \XSolidBrush & \XSolidBrush & 29.196 & 0.855 & 3.72 & 598.86 \\
        \XSolidBrush & \CheckmarkBold & \CheckmarkBold & \cellcolor{mycyan}\textcolor{blue}{30.357} & \cellcolor{mycyan}\textcolor{blue}{0.872} & 3.71 & 599.32 \\
        \CheckmarkBold & \XSolidBrush & \CheckmarkBold & 29.572 & 0.865 & 3.71 & 599.37 \\
        \CheckmarkBold & \CheckmarkBold & \XSolidBrush & 29.240 & 0.857 & 3.72 & 600.07 \\
        \XSolidBrush & \XSolidBrush & \CheckmarkBold & 29.337 & 0.859 & 3.70 & 598.62 \\
        \midrule
        \CheckmarkBold & \CheckmarkBold & \CheckmarkBold & \cellcolor{mypink}\textcolor{red}{31.371} & \cellcolor{mypink}\textcolor{red}{0.897} & 3.72 & 600.07 \\
        \hline
      \end{tabular}
    }
    \label{abla_PGSF}
  \end{minipage}
  \hfill
  \begin{minipage}[t]{0.52\textwidth}
    \centering
    \captionof{table}{Efficiency comparisons.}
    \vspace{-0.3cm}
    \label{tab:efficiency}
    \renewcommand\arraystretch{1.05}
    \resizebox{\linewidth}{!}{
      \begin{tabular}{l|ccc|c}
    \hline
    Settings      & DiffSCI & LADE-DUN & PSRSCI & RealCASSI \\
    \hline
    Category & CVPR2024 & ECCV2024 & ICLR2025 & Ours \\
    Diffusion Model & HSI   & HSI   & SD    & SD \\
    PSNR($\uparrow$)  & /     & 30.659 &  30.868     & 31.371 \\
    Training Step & 2     & 2     & 2     & 1 \\
    Sample Step  & 50    & 5     & 50    & 1 \\
    Flops (G) & /     & 50.13 & 3300.56 & 600.07 \\
    Infer Time(s) & 84.54 & 0.81  & 8.9   & 1.07 \\
    \hline
    \end{tabular}%
    }
  \end{minipage}

  \vspace{-12pt}
\end{table*}

\begin{figure*}[!t]
    \centering

    \begin{minipage}[t]{0.34\linewidth}
        \vspace{0pt}
        \centering
        \includegraphics[width=\linewidth]
        {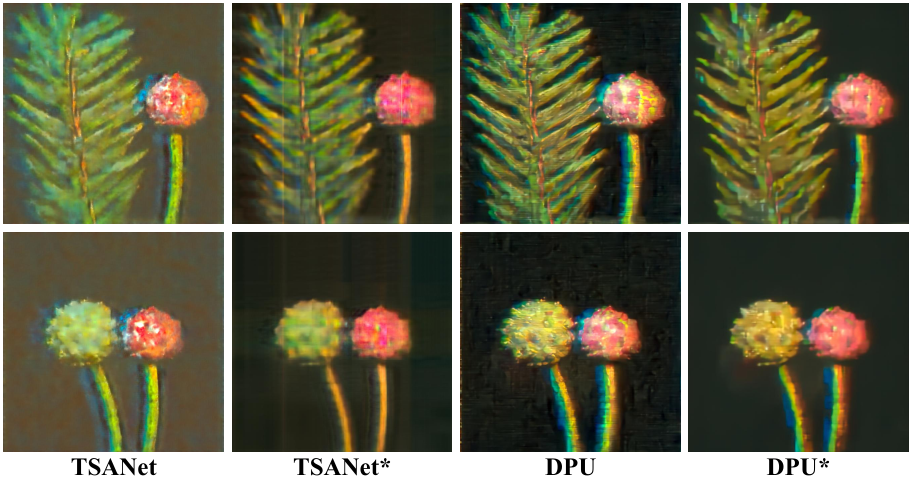}

        \vspace{-4pt}
        \textbf{(a)}
    \end{minipage}
    \hfill
    \begin{minipage}[t]{0.18\linewidth}
        \vspace{0pt}
        \centering
        \includegraphics[width=\linewidth]
        {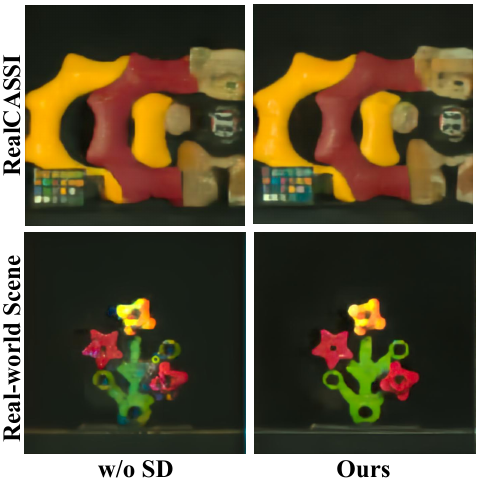}

        \vspace{-4pt}
        \textbf{(b)}
    \end{minipage}
    \hfill
    \begin{minipage}[t]{0.44\linewidth}
        \vspace{0pt}
        \centering
        \includegraphics[width=\linewidth]
        {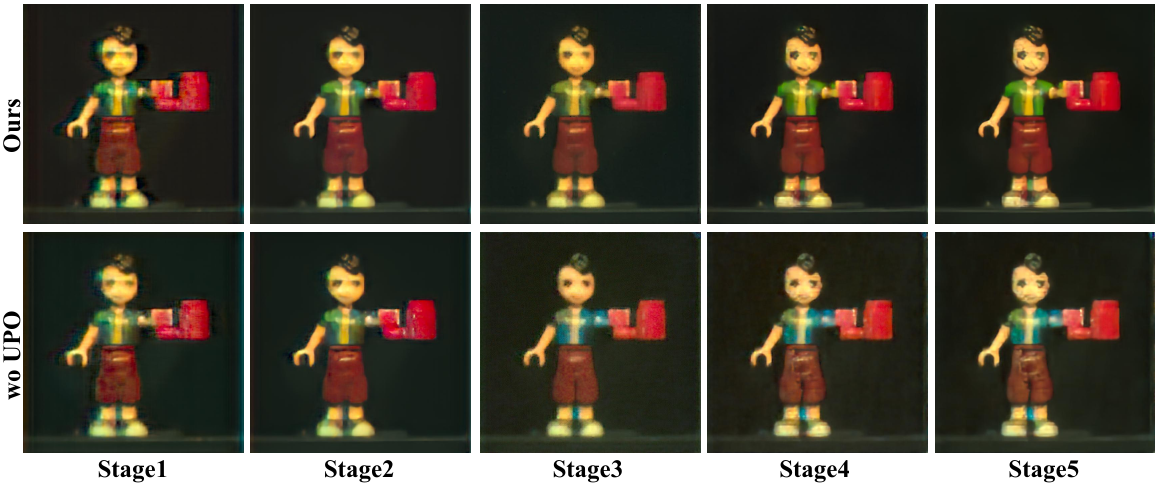}

        \vspace{-4pt}
        \textbf{(c)}
    \end{minipage}

    \vspace{-8pt}
    \caption{
        \textbf{Ablation visualizations in real scenes.}
        Comparisons between
        \textbf{(a)} methods trained using the traditional pipeline
        and our proposed pipeline,
        \textbf{(b)} Ours and w/o SD, and
        \textbf{(c)} Ours and w/o UPO.
        Please zoom in or refer to Supplementary for better.
    }
    \label{fig:vis_ablation_all}
\end{figure*}

\noindent{\textbf{Comparison Methods.}}
To provide a fair and comprehensive evaluation, we compare our method against end-to-end methods: TSANet~\cite{meng2020TSANetECCV} and CST~\cite{cai2022coarse}; unfolding-based methods: DAUHST~\cite{cai2022DAUNetNips}, PADUT~\cite{li2023PADUTICCV}, RDLUF~\cite{dong2023RDLUF}, DPU~\cite{zhang2024dpuCVPR}, and SSR~\cite{zhang2024SSRCVPR}; and diffusion-based methods: LADE-DUN~\cite{wu2024LADEECCV} and PSRSCI~\cite{zeng2025spectralICLR}.
For a controlled and reproducible comparison, we retrain all methods on the same realistic degradation pipeline and evaluate them on the unified RealCASSI-Benchmark.
In real scenes, the quantitative metrics and visual comparisons are computed from the corresponding open-released results.
\textit{We re-render all visualizations via the same HSI2sRGB and re-compute all evaluation scores with a unified protocol.}
Due to the unavailability of the weights and core codes, the published performance of DiffSCI~\cite{pan2024diffsci} was used as a reference in Table \ref{tab:efficiency}.

\vspace{-8pt}
\subsection{Ablation Study}
\vspace{-6pt}
\subsection{Results}
\vspace{-2pt}

\noindent{\textbf{RealCASSI-Benchmark and other scenes.}}  
As shown in Table \ref{tab:com_results}, our method achieves the best overall performance among all compared approaches.
Compared with the latest SSR, LADE-DUN, and PSRSCI, our model improves the average PSNR by +0.63 dB, +0.71 dB, and +0.50 dB, and the average SSIM by +0.01, +0.01, and +0.03, respectively.
Moreover, our approach yields the lowest SAM, indicating superior spectral consistency.
Both the full-scene results and the zoomed-in regions in Fig.~\ref{fig:vis_comparison_all}(a) show that our method produces finer spatial details, and sharper edges than others.
To further verify the performance in diverse indoor/outdoor scenes, we add validations on ICVL\cite{icvl}, Harvard\cite{Harward}, and NTIRE\cite{NTIRE2020}, with 50, 20, and 10 testing images. 
As shown in Table \ref{benchmark_valid_other}, our RealCASSI consistently ranks first among prior methods.
Besides, Table \ref{tab:efficiency} demonstrates Ours achieves a superior performance-efficiency trade-off, where `Infer Time’ denotes the total inference time dealing with ten $256 \times 256$ images. 
Ours delivers an $8.3 \times$ speedup and $5.5 \times$ FLOPs reduction over PSRSCI, while outperforming LADE-DUN in reconstruction quality at a highly competitive inference latency.

\noindent{\textbf{Real Dataset.}}
Real-scene results in Fig.~\ref{fig:teaser} indicates Ours produces cleaner backgrounds, sharper edges, and fewer spatial inconsistencies across spectral bands. Table~\ref{tab:nriqa_real} shows that our method achieves the best LIQE score and a tied-best MANIQA score. Random wavelength-wise results are further drawn in Fig.~\ref{fig:vis_comparison_all}(b). 
The consistently recovered spatial structures across these bands provide complementary evidence of spectral fidelity. 
Together with the spectrometer-based curve comparisons in Fig.~\ref{fig:teaser}, these results validate spectral consistency from both spectral and spatial perspectives. 
Every wavelength-wise results are in Supplementary.

\noindent{\textbf{Investigation of our pipeline.}}
Performance of TSANet and DPU on the conventional pipeline with only shot noise and our pipeline are illustrated in  Fig.~\ref{fig:vis_ablation_all}.
We can infer that methods on our pipeline (denoted by *) exhibit noticeably cleaner backgrounds, fewer artifacts, and sharper structures.
It indicates our pipeline effectively reduces the Simu-to-Real gap.

\noindent{\textbf{Investigation of PGSF.}} 
As shown in Table~\ref{abla_PGSF}, we ablate the three components of PGSF, including Spectral Calibration (SpeCa), Spatial Calibration (SpaCa), and Physics-guided Fusion (PF).
Removing all components causes a significant PSNR drop of 2.175 dB, confirming the overall effectiveness of PGSF.
Individually, excluding SpeCa and SpaCa leads to 1.014 dB and 1.799 dB decreases, revealing the respective roles in maintaining spectral and spatial consistency.
Eliminating PF results in a 2.131 dB drop, demonstrating that our physic-guided fusion effectively cooperates measurement prior and physics structural prior.

\noindent{\textbf{Investigation of Physics Structural Prior.}}
As shown in Table~\ref{abla_sd} and Fig. \ref{fig:vis_ablation_all}, removing the pre-trained SD branch leads to 2.101 dB PSNR drop and 0.035 decline in SSIM, confirming the crucial role of the diffusion-based physics structural prior.
Without SD, the reconstruction suffers from degraded structures and missing textures, while integrating SD restores sharper boundaries and richer spatial details under both compression and imaging degradations.
Despite our RealCASSI containing overall 1242.76M parameters, our LoRA-based one-step fine-tuning introduces only 0.83 M additional trainable parameters (3.72 M vs. 2.89 M), showing that RealCASSI efficiently leverages large-model priors for realistic and detailed reconstruction.
Note that, the slight discrepancy between 0.83 M and the former 0.75M (attributed to LoRA) arises from our sRGB2HSI.

\noindent{\textbf{Investigation of UPO.}}
As shown in Table~\ref{abla_sd} and Fig.~\ref{fig:vis_ablation_all}, the absence of UPO causes reconstruction quality to deteriorate across unfolding stages after the physical structural prior is injected, showing structural prior guides our RealCASSI to progressively achieve reconstruction reinforcement.

\vspace{-10pt}
\section{Conclusion}
\label{sec:conclusion}
\vspace{-2pt}
In this paper, we analyze the challenges of real-world CASSI reconstruction, focusing on a realistic pipeline synthesis.
We propose RealCASSI, which integrates a pretrained one-step diffusion model as the physics structural prior, assisting with PGSF and UPO for progressively high-fidelity reconstruction.
RealCASSI-Benchmark is constructed to provide a real-world evaluation protocol.
Extensive experiments demonstrate that RealCASSI achieves outstanding performance on real data, offering a new perspective to introduce pretrained SD for high-fidelity real-world CASSI reconstruction, which can be transferred to CACTI and other related systems.

\bibliography{aaai2027}

\begin{thebibliography}{45}
\providecommand{\natexlab}[1]{#1}

\bibitem[{Aeschbacher, Wu, and Timofte(2017)}]{icvl}
Aeschbacher, J.; Wu, J.; and Timofte, R. 2017.
\newblock In Defense of Shallow Learned Spectral Reconstruction From RGB Images.
\newblock In \emph{Proceedings of the IEEE International Conference on Computer Vision (ICCV) Workshops}.

\bibitem[{Arad et~al.(2020)Arad, Timofte, Ben-Shahar, Lin, and Finlayson}]{NTIRE2020}
Arad, B.; Timofte, R.; Ben-Shahar, O.; Lin, Y.-T.; and Finlayson, G.~D. 2020.
\newblock Ntire 2020 challenge on spectral reconstruction from an rgb image.
\newblock In \emph{Proceedings of the IEEE/CVF Conference on Computer Vision and Pattern Recognition Workshops}, 446--447.

\bibitem[{Bioucas-Dias and Figueiredo(2007)}]{bioucas2007PriorTIP}
Bioucas-Dias, J.~M.; and Figueiredo, M.~A. 2007.
\newblock A new TwIST: Two-step iterative shrinkage/thresholding algorithms for image restoration.
\newblock \emph{IEEE Transactions on Image processing}, 16(12): 2992--3004.

\bibitem[{Cai et~al.(2022{\natexlab{a}})Cai, Lin, Hu, Wang, Yuan, Zhang, Timofte, and Van~Gool}]{cai2022coarse}
Cai, Y.; Lin, J.; Hu, X.; Wang, H.; Yuan, X.; Zhang, Y.; Timofte, R.; and Van~Gool, L. 2022{\natexlab{a}}.
\newblock Coarse-to-fine sparse transformer for hyperspectral image reconstruction.
\newblock In \emph{European conference on computer vision}, 686--704. Springer.

\bibitem[{Cai et~al.(2022{\natexlab{b}})Cai, Lin, Hu, Wang, Yuan, Zhang, Timofte, and Van~Gool}]{cai2022MSTCVPR}
Cai, Y.; Lin, J.; Hu, X.; Wang, H.; Yuan, X.; Zhang, Y.; Timofte, R.; and Van~Gool, L. 2022{\natexlab{b}}.
\newblock Mask-guided spectral-wise transformer for efficient hyperspectral image reconstruction.
\newblock In \emph{Proceedings of the IEEE/CVF conference on computer vision and pattern recognition}, 17502--17511.

\bibitem[{Cai et~al.(2022{\natexlab{c}})Cai, Lin, Wang, Yuan, Ding, Zhang, Timofte, and Gool}]{cai2022DAUNetNips}
Cai, Y.; Lin, J.; Wang, H.; Yuan, X.; Ding, H.; Zhang, Y.; Timofte, R.; and Gool, L.~V. 2022{\natexlab{c}}.
\newblock Degradation-aware unfolding half-shuffle transformer for spectral compressive imaging.
\newblock \emph{Advances in Neural Information Processing Systems}, 35: 37749--37761.

\bibitem[{Chakrabarti and Zickler(2011)}]{Harward}
Chakrabarti, A.; and Zickler, T. 2011.
\newblock Statistics of real-world hyperspectral images.
\newblock In \emph{CVPR 2011}, 193--200. IEEE.

\bibitem[{Choi et~al.(2017)Choi, Kim, Gutierrez, Jeon, and Nam}]{choi2017KAISTACM}
Choi, I.; Kim, M.~H.; Gutierrez, D.; Jeon, D.~S.; and Nam, G. 2017.
\newblock High-quality hyperspectral reconstruction using a spectral prior.
\newblock Technical report.

\bibitem[{Dong et~al.(2023)Dong, Gao, Qiu, Li, Yang, and Shi}]{dong2023RDLUF}
Dong, Y.; Gao, D.; Qiu, T.; Li, Y.; Yang, M.; and Shi, G. 2023.
\newblock Residual degradation learning unfolding framework with mixing priors across spectral and spatial for compressive spectral imaging.
\newblock In \emph{Proceedings of the IEEE/CVF Conference on Computer Vision and Pattern Recognition}, 22262--22271.

\bibitem[{Esser et~al.(2024)Esser, Kulal, Blattmann, Entezari, M{\"u}ller, Saini, Levi, Lorenz, Sauer, Boesel et~al.}]{esser2024DMICML}
Esser, P.; Kulal, S.; Blattmann, A.; Entezari, R.; M{\"u}ller, J.; Saini, H.; Levi, Y.; Lorenz, D.; Sauer, A.; Boesel, F.; et~al. 2024.
\newblock Scaling rectified flow transformers for high-resolution image synthesis.
\newblock In \emph{Forty-first international conference on machine learning}.

\bibitem[{Ho, Jain, and Abbeel(2020)}]{ho2020DMNIPs}
Ho, J.; Jain, A.; and Abbeel, P. 2020.
\newblock Denoising diffusion probabilistic models.
\newblock \emph{Advances in neural information processing systems}, 33: 6840--6851.

\bibitem[{Hu et~al.(2022)Hu, Cai, Lin, Wang, Yuan, Zhang, Timofte, and Van~Gool}]{hu2022hdnetCVPR}
Hu, X.; Cai, Y.; Lin, J.; Wang, H.; Yuan, X.; Zhang, Y.; Timofte, R.; and Van~Gool, L. 2022.
\newblock Hdnet: High-resolution dual-domain learning for spectral compressive imaging.
\newblock In \emph{Proceedings of the IEEE/CVF Conference on Computer Vision and Pattern Recognition}, 17542--17551.

\bibitem[{Huang et~al.(2021)Huang, Dong, Yuan, Wu, and Shi}]{huang2021DGSMPCVPR}
Huang, T.; Dong, W.; Yuan, X.; Wu, J.; and Shi, G. 2021.
\newblock Deep gaussian scale mixture prior for spectral compressive imaging.
\newblock In \emph{Proceedings of the IEEE/CVF Conference on Computer Vision and Pattern Recognition}, 16216--16225.

\bibitem[{Kittle et~al.(2010)Kittle, Choi, Wagadarikar, and Brady}]{kittle2010SparsityAO}
Kittle, D.; Choi, K.; Wagadarikar, A.; and Brady, D.~J. 2010.
\newblock Multiframe image estimation for coded aperture snapshot spectral imagers.
\newblock \emph{Applied optics}, 49(36): 6824--6833.

\bibitem[{Li et~al.(2023)Li, Fu, Liu, and Zhang}]{li2023PADUTICCV}
Li, M.; Fu, Y.; Liu, J.; and Zhang, Y. 2023.
\newblock Pixel adaptive deep unfolding transformer for hyperspectral image reconstruction.
\newblock In \emph{Proceedings of the IEEE/CVF International Conference on Computer Vision}, 12959--12968.

\bibitem[{Liu et~al.(2025)Liu, Wang, Chen, Cao, Zhang, Zhang, and Yang}]{liu2025one}
Liu, X.; Wang, Y.; Chen, Z.; Cao, J.; Zhang, H.; Zhang, Y.; and Yang, X. 2025.
\newblock One-step diffusion model for image motion-deblurring.
\newblock \emph{arXiv preprint arXiv:2503.06537}.

\bibitem[{Liu et~al.(2018{\natexlab{a}})Liu, Yuan, Suo, Brady, and Dai}]{liu2018PriorPAMI}
Liu, Y.; Yuan, X.; Suo, J.; Brady, D.~J.; and Dai, Q. 2018{\natexlab{a}}.
\newblock Rank minimization for snapshot compressive imaging.
\newblock \emph{IEEE transactions on pattern analysis and machine intelligence}, 41(12): 2990--3006.

\bibitem[{Liu et~al.(2018{\natexlab{b}})Liu, Yuan, Suo, Brady, and Dai}]{liu2018rankPAMI}
Liu, Y.; Yuan, X.; Suo, J.; Brady, D.~J.; and Dai, Q. 2018{\natexlab{b}}.
\newblock Rank minimization for snapshot compressive imaging.
\newblock \emph{IEEE transactions on pattern analysis and machine intelligence}, 41(12): 2990--3006.

\bibitem[{Meng, Ma, and Yuan(2020)}]{meng2020TSANetECCV}
Meng, Z.; Ma, J.; and Yuan, X. 2020.
\newblock End-to-end low cost compressive spectral imaging with spatial-spectral self-attention.
\newblock In \emph{European conference on computer vision}, 187--204. Springer.

\bibitem[{Pan et~al.(2024)Pan, Zeng, Cao, Zhang, and Chen}]{pan2024diffsci}
Pan, Z.; Zeng, H.; Cao, J.; Zhang, K.; and Chen, Y. 2024.
\newblock Diffsci: Zero-shot snapshot compressive imaging via iterative spectral diffusion model.
\newblock In \emph{Proceedings of the IEEE/CVF Conference on Computer Vision and Pattern Recognition}, 25297--25306.

\bibitem[{Park et~al.(2007)Park, Lee, Grossberg, and Nayar}]{park2007CAVEICCV}
Park, J.-I.; Lee, M.-H.; Grossberg, M.~D.; and Nayar, S.~K. 2007.
\newblock Multispectral imaging using multiplexed illumination.
\newblock In \emph{2007 IEEE 11th International Conference on Computer Vision}, 1--8. IEEE.

\bibitem[{Rafailov et~al.(2023)Rafailov, Sharma, Mitchell, Manning, Ermon, and Finn}]{rafailov2023DPONips}
Rafailov, R.; Sharma, A.; Mitchell, E.; Manning, C.~D.; Ermon, S.; and Finn, C. 2023.
\newblock Direct preference optimization: Your language model is secretly a reward model.
\newblock \emph{Advances in neural information processing systems}, 36: 53728--53741.

\bibitem[{Rombach et~al.(2022{\natexlab{a}})Rombach, Blattmann, Lorenz, Esser, and Ommer}]{rombach2022DMCVPR}
Rombach, R.; Blattmann, A.; Lorenz, D.; Esser, P.; and Ommer, B. 2022{\natexlab{a}}.
\newblock High-resolution image synthesis with latent diffusion models.
\newblock In \emph{Proceedings of the IEEE/CVF conference on computer vision and pattern recognition}, 10684--10695.

\bibitem[{Rombach et~al.(2022{\natexlab{b}})Rombach, Blattmann, Lorenz, Esser, and Ommer}]{rombach2022InpaitingCVPR}
Rombach, R.; Blattmann, A.; Lorenz, D.; Esser, P.; and Ommer, B. 2022{\natexlab{b}}.
\newblock High-resolution image synthesis with latent diffusion models.
\newblock In \emph{Proceedings of the IEEE/CVF conference on computer vision and pattern recognition}, 10684--10695.

\bibitem[{Rombach et~al.(2022{\natexlab{c}})Rombach, Blattmann, Lorenz, Esser, and Ommer}]{rombach2022SDCVPR}
Rombach, R.; Blattmann, A.; Lorenz, D.; Esser, P.; and Ommer, B. 2022{\natexlab{c}}.
\newblock High-resolution image synthesis with latent diffusion models.
\newblock In \emph{Proceedings of the IEEE/CVF conference on computer vision and pattern recognition}, 10684--10695.

\bibitem[{Rombach et~al.(2022{\natexlab{d}})Rombach, Blattmann, Lorenz, Esser, and Ommer}]{rombach2022LoRACVPR}
Rombach, R.; Blattmann, A.; Lorenz, D.; Esser, P.; and Ommer, B. 2022{\natexlab{d}}.
\newblock High-resolution image synthesis with latent diffusion models.
\newblock In \emph{Proceedings of the IEEE/CVF conference on computer vision and pattern recognition}, 10684--10695.

\bibitem[{Spetlik, Rozumnyi, and Matas(2024)}]{spetlik2024DeblurWACV}
Spetlik, R.; Rozumnyi, D.; and Matas, J. 2024.
\newblock Single-image deblurring, trajectory and shape recovery of fast moving objects with denoising diffusion probabilistic models.
\newblock In \emph{Proceedings of the IEEE/CVF Winter Conference on Applications of Computer Vision}, 6857--6866.

\bibitem[{{Stability AI}(2022)}]{sd21-base}
{Stability AI}. 2022.
\newblock Stable Diffusion 2.1 Base.

\bibitem[{Wagadarikar et~al.(2008)Wagadarikar, John, Willett, and Brady}]{wagadarikar2008SD-CASSIAO}
Wagadarikar, A.; John, R.; Willett, R.; and Brady, D. 2008.
\newblock Single disperser design for coded aperture snapshot spectral imaging.
\newblock \emph{Applied optics}, 47(10): B44--B51.

\bibitem[{Wang et~al.(2025)Wang, Gong, Zhang, Chen, Liu, Gu, Liu, Zhang, and Yang}]{wang2025osdfaceCVPR}
Wang, J.; Gong, J.; Zhang, L.; Chen, Z.; Liu, X.; Gu, H.; Liu, Y.; Zhang, Y.; and Yang, X. 2025.
\newblock Osdface: One-step diffusion model for face restoration.
\newblock In \emph{Proceedings of the Computer Vision and Pattern Recognition Conference}, 12626--12636.

\bibitem[{Wang et~al.(2015)Wang, Xiong, Gao, Shi, Zeng, and Wu}]{wang2015CASSICVPR}
Wang, L.; Xiong, Z.; Gao, D.; Shi, G.; Zeng, W.; and Wu, F. 2015.
\newblock High-speed hyperspectral video acquisition with a dual-camera architecture.
\newblock In \emph{Proceedings of the IEEE Conference on Computer Vision and Pattern Recognition}, 4942--4950.

\bibitem[{Wang et~al.(2024)Wang, Yang, Chen, Wang, Guo, Chau, Liu, Qiao, Kot, and Wen}]{wang2024SRDMCVPR}
Wang, Y.; Yang, W.; Chen, X.; Wang, Y.; Guo, L.; Chau, L.-P.; Liu, Z.; Qiao, Y.; Kot, A.~C.; and Wen, B. 2024.
\newblock Sinsr: diffusion-based image super-resolution in a single step.
\newblock In \emph{Proceedings of the IEEE/CVF conference on computer vision and pattern recognition}, 25796--25805.

\bibitem[{Wu et~al.(2024{\natexlab{a}})Wu, Sun, Ma, and Zhang}]{wu2024OSEDiffNIPs}
Wu, R.; Sun, L.; Ma, Z.; and Zhang, L. 2024{\natexlab{a}}.
\newblock One-step effective diffusion network for real-world image super-resolution.
\newblock \emph{Advances in Neural Information Processing Systems}, 37: 92529--92553.

\bibitem[{Wu et~al.(2024{\natexlab{b}})Wu, Lu, Fu, and Yuan}]{wu2024LADEECCV}
Wu, Z.; Lu, R.; Fu, Y.; and Yuan, X. 2024{\natexlab{b}}.
\newblock Latent diffusion prior enhanced deep unfolding for snapshot spectral compressive imaging.
\newblock In \emph{European Conference on Computer Vision}, 164--181. Springer.

\bibitem[{Wu et~al.(2025)Wu, Zheng, Jiang, and Yuan}]{wu2025realism}
Wu, Z.; Zheng, S.; Jiang, P.-T.; and Yuan, X. 2025.
\newblock Realism Control One-step Diffusion for Real-World Image Super-Resolution.
\newblock \emph{arXiv preprint arXiv:2509.10122}.

\bibitem[{Yang et~al.(2022)Yang, Wu, Shi, Lao, Gong, Cao, Wang, and Yang}]{yang2022maniqa}
Yang, S.; Wu, T.; Shi, S.; Lao, S.; Gong, Y.; Cao, M.; Wang, J.; and Yang, Y. 2022.
\newblock Maniqa: Multi-dimension attention network for no-reference image quality assessment.
\newblock In \emph{Proceedings of the IEEE/CVF conference on computer vision and pattern recognition}, 1191--1200.

\bibitem[{Yorimoto and Han(2021)}]{yorimoto2021hypermixnetICCV}
Yorimoto, K.; and Han, X.-H. 2021.
\newblock HyperMixNet: Hyperspectral image reconstruction with deep mixed network from a snapshot measurement.
\newblock In \emph{Proceedings of the IEEE/CVF International Conference on Computer Vision}, 1184--1193.

\bibitem[{Yuan(2016)}]{yuan2016TVICIP}
Yuan, X. 2016.
\newblock Generalized alternating projection based total variation minimization for compressive sensing.
\newblock In \emph{2016 IEEE International conference on image processing (ICIP)}, 2539--2543. IEEE.

\bibitem[{Zeng et~al.(2025)Zeng, Sun, Chen, Su, and Xu}]{zeng2025spectralICLR}
Zeng, H.; Sun, B.; Chen, Y.; Su, J.; and Xu, Y. 2025.
\newblock Spectral Compressive Imaging via Unmixing-driven Subspace Diffusion Refinement.
\newblock In \emph{The Thirteenth International Conference on Learning Representations}.

\bibitem[{Zhang et~al.(2024{\natexlab{a}})Zhang, Zeng, Cao, Chen, Yu, and Zhao}]{zhang2024dpuCVPR}
Zhang, J.; Zeng, H.; Cao, J.; Chen, Y.; Yu, D.; and Zhao, Y.-P. 2024{\natexlab{a}}.
\newblock Dual prior unfolding for snapshot compressive imaging.
\newblock In \emph{Proceedings of the IEEE/CVF Conference on Computer Vision and Pattern Recognition}, 25742--25752.

\bibitem[{Zhang et~al.(2024{\natexlab{b}})Zhang, Zeng, Chen, Yu, and Zhao}]{zhang2024SSRCVPR}
Zhang, J.; Zeng, H.; Chen, Y.; Yu, D.; and Zhao, Y.-P. 2024{\natexlab{b}}.
\newblock Improving spectral snapshot reconstruction with spectral-spatial rectification.
\newblock In \emph{Proceedings of the IEEE/CVF Conference on Computer Vision and Pattern Recognition}, 25817--25826.

\bibitem[{Zhang et~al.(2021)Zhang, Wang, Zhang, and Huang}]{zhang2021rankCVPR}
Zhang, S.; Wang, L.; Zhang, L.; and Huang, H. 2021.
\newblock Learning tensor low-rank prior for hyperspectral image reconstruction.
\newblock In \emph{Proceedings of the IEEE/CVF conference on computer vision and pattern recognition}, 12006--12015.

\bibitem[{Zhang et~al.(2023)Zhang, Zhai, Wei, Yang, and Ma}]{zhang2023liqe}
Zhang, W.; Zhai, G.; Wei, Y.; Yang, X.; and Ma, K. 2023.
\newblock Blind image quality assessment via vision-language correspondence: A multitask learning perspective.
\newblock In \emph{Proceedings of the IEEE/CVF conference on computer vision and pattern recognition}, 14071--14081.

\bibitem[{Zhang et~al.(2022)Zhang, Zhang, Xiong, Sun, and Zhang}]{zhang2022herosnetCVPR}
Zhang, X.; Zhang, Y.; Xiong, R.; Sun, Q.; and Zhang, J. 2022.
\newblock Herosnet: Hyperspectral explicable reconstruction and optimal sampling deep network for snapshot compressive imaging.
\newblock In \emph{Proceedings of the IEEE/CVF Conference on Computer Vision and Pattern Recognition}, 17532--17541.

\bibitem[{Zheng et~al.(2021)Zheng, Liu, Meng, Qiao, Tong, Yang, Han, and Yuan}]{zheng2021PNPPR}
Zheng, S.; Liu, Y.; Meng, Z.; Qiao, M.; Tong, Z.; Yang, X.; Han, S.; and Yuan, X. 2021.
\newblock Deep plug-and-play priors for spectral snapshot compressive imaging.
\newblock \emph{Photonics Research}, 9(2): B18--B29.

\end{thebibliography}

\newpage

\section{Supplementary}

\noindent\textbf{The supplementary is organized as follows:}

\begin{itemize}

\item Formulation and visualization of our RealCASSI-Benchmark.
\begin{itemize}
    \item \textcolor{blue}{Figures~\ref{Sup_rgb_bench_com}, \ref{Sup_vis_bench_now}, and \ref{Sup_vis_realcassi_ben}.}
\end{itemize}

\item  Real-world performance comparison under two pipelines.
\begin{itemize}
    \item \textcolor{blue}{Figure~\ref{Sup_abla_benchmark_com}.}
\end{itemize}

\item Additional visualization results for the ablation study on UPO.
\begin{itemize}
    \item \textcolor{blue}{Figure~\ref{Sup_abla_dpo}.}
\end{itemize}

\item  Visual comparisons on the RealCASSI-Benchmark.
\begin{itemize}
    \item \textcolor{blue}{Figures~\ref{sup_simu_all}, \ref{Sup_vis_smu1}, \ref{Sup_vis_smu2}, \ref{Sup_vis_smu3}, and \ref{Sup_vis_smu4}.}
\end{itemize}

\item  All wavelength-wise visualization in real-world scenes.
\begin{itemize}
    \item \textcolor{blue}{Figures~\ref{Sup_vis_toy1}, \ref{Sup_vis_toy2}, \ref{Sup_vis_toy3}, and \ref{Sup_vis_toy4}.}
\end{itemize}

\end{itemize}

\subsection{Formulation and visualization of our RealCASSI-Benchmark}
\label{sup_benchmark}

\subsubsection{Data Construction and Scene Visualization}

Two public HSI datasets, CAVE \citep{park2007CAVEICCV} and KAIST \citep{choi2017KAISTACM}, are used.
The CAVE dataset contains 32 hyperspectral images, each with a spatial resolution of $512 \times 512$ pixels.
The KAIST dataset consists of 30 hyperspectral images with a high spatial resolution of $2704 \times 3376$ pixels.

\textbf{In the conventional setting:}
Ten $256 \times 256$ crops downsampled by a factor of $4$ from KAIST, together with the ideal compression degradation, are adopted as the existing evaluation benchmark.

\textbf{In our RealCASSI-Benchmark:}
We crop ten $512 \times 512$ regions downsampled by a factor of $2$ from KAIST, using a fixed degradation configuration defined in our synthetic degradation pipeline.

As shown in Fig.~\ref{Sup_rgb_bench_com}, the scenes are identical in the RealCASSI-Benchmark and the existing benchmark, differing in the downsampling scale applied to the original $2704 \times 3376$ images.

\begin{figure*}[!ht]
	\centering
	\includegraphics[width=0.98\textwidth]{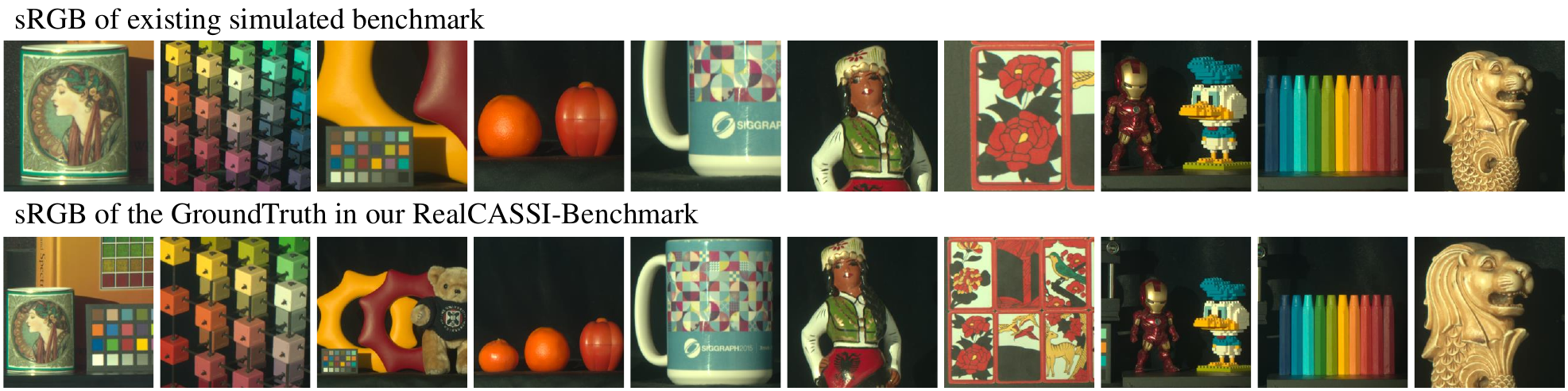}%
    \vspace{-0.2cm}
	\caption{\textbf{Scene Visualization.} The Groundtruth images of existing benchmark and our RealCASSI-Benchmark are shown in the sRGB domain. }
	\label{Sup_rgb_bench_com}
    \vspace{-0.2cm}
\end{figure*}

\subsubsection{Benchmark Construction and Comparison}
With the same scene partitioning, we report the degradation differences between the existing benchmark and our RealCASSI-Benchmark.

\begin{figure*}[!t]
	\centering
	\includegraphics[width=0.98\textwidth]{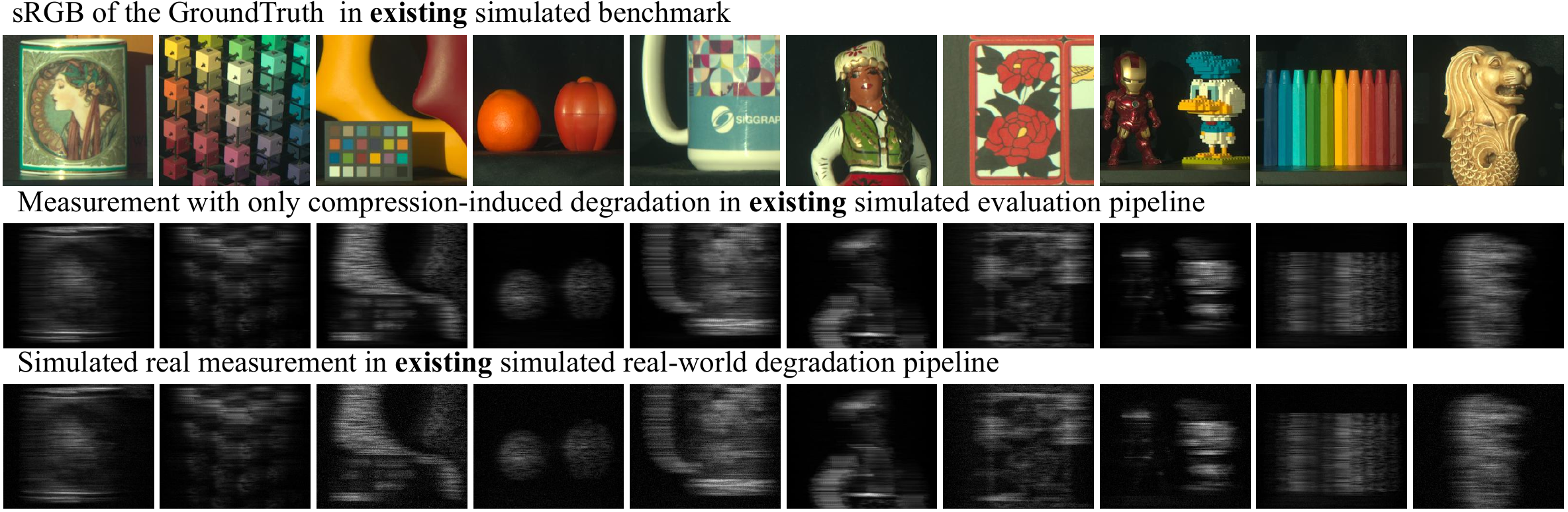}%
    \vspace{-0.2cm}
	\caption{\textbf{Visualization of the existing benchmark.} The existing benchmark focuses on the compression pipeline under relatively ideal imaging conditions, and shot noise is added to retrain the network for real-world use.}
	\label{Sup_vis_bench_now}
\end{figure*}

\begin{figure*}[!t]
	\centering
	\includegraphics[width=0.98\textwidth]{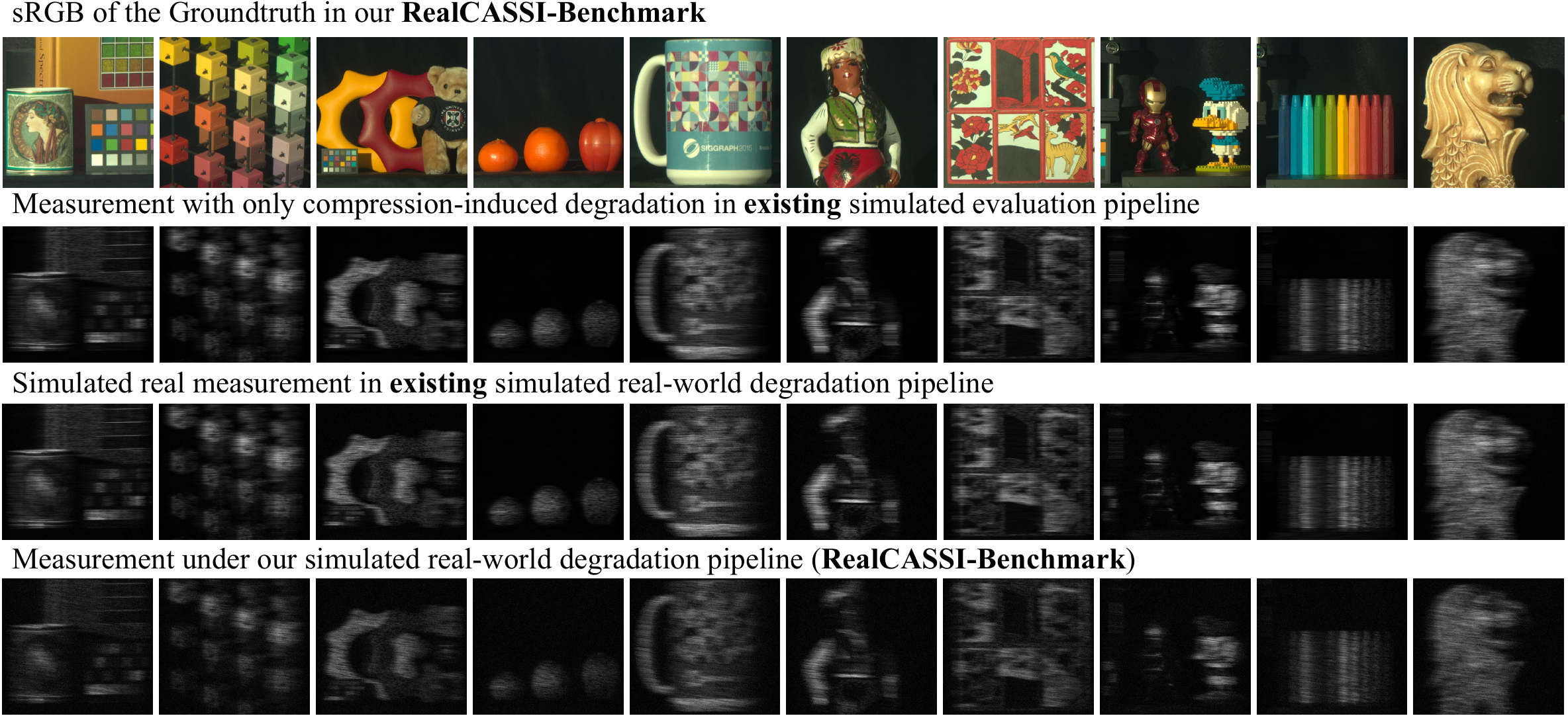}%
	\caption{\textbf{Visualization Comparisons.} The last row shows simulated real-world measurements in our RealCASSI-Benchmark.  
    The second and third rows show the same scene under the existing evaluation pipeline and simulated degradation pipeline.
    }
	\label{Sup_vis_realcassi_ben}
\end{figure*}

\noindent{\textbf{Degradation in existing benchmark.}}
The existing evaluation benchmark follows the ideal compression degradation described in Section 3.1.
Shot noise is additionally introduced when adapting models to real-world scenarios.
As shown in Fig.~\ref{Sup_vis_bench_now}, we visualize the corresponding measurements used for evaluation and real-world inference.
In summary, the conventional benchmark focuses on a relatively idealized compression pipeline, with shot noise appended to reduce the Sim2Real gap.

\begin{figure*}[!t]
	\centering
	\includegraphics[width=0.98\textwidth]{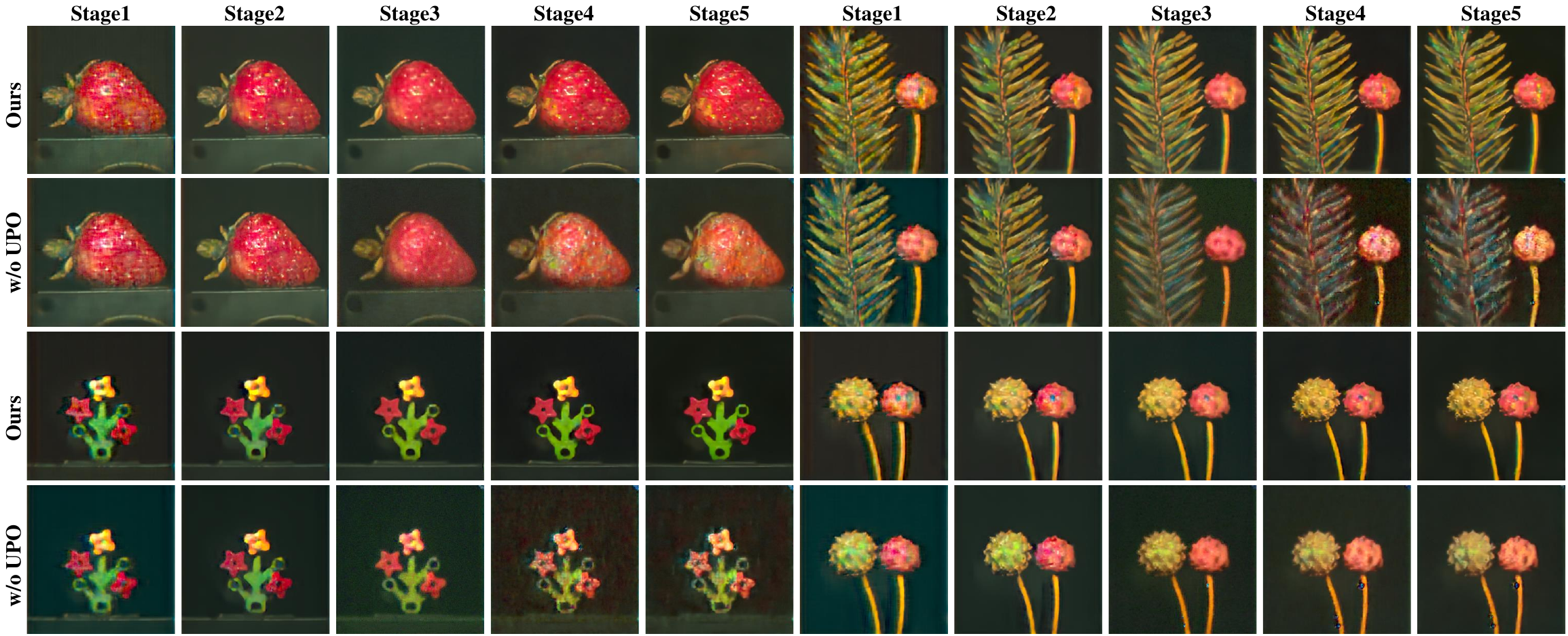}%
    \vspace{-0.2cm}
	\caption{\textbf{Reconstruction comparisons.} Visualization of four additional real-world scenes when removing our UPO module. The results indicate that UPO enforces the physics-based structural prior to progressively strengthen the reconstruction process.}
	\label{Sup_abla_dpo}
    \vspace{-0.2cm}
\end{figure*}

\begin{figure*}[!t]
	\centering
	\includegraphics[width=0.70\textwidth]{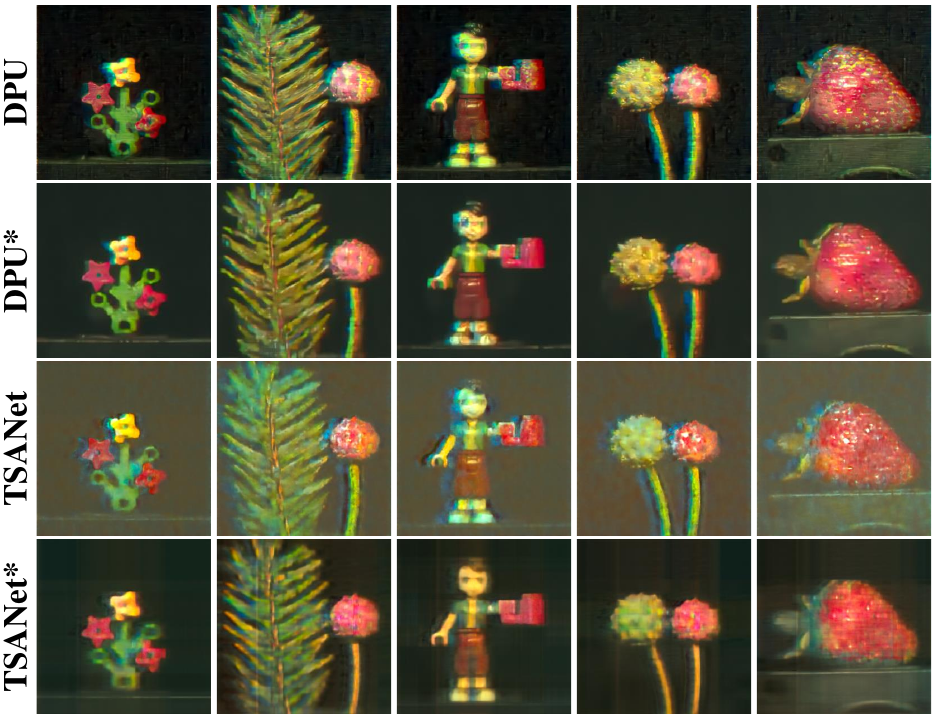}%
    \vspace{-0.2cm}
	\caption{Comparisons of methods trained on the traditional pipeline and our pipeline (denoted as *), evaluated on real-world scenes.}
    \label{Sup_abla_benchmark_com}
    \vspace{-0.2cm}
\end{figure*}

\noindent{\textbf{Degradation in our RealCASSI-Benchmark.}}
The formulated degradation of our RealCASSI-Benchmark is as follows:
{
\vspace{-8pt}
\begin{equation}
\label{eq:Freal2}
\begin{aligned}
\mathbf{Y}
&=
\mathcal{Q}\!\left(
\sum_{\ell=1}^{L}
\big(
\textcolor{blue}{\mathbf{X}^{d}_\ell}
\odot
\textcolor{blue}{\mathbf{M}^{d}_\ell}
\big)
+
\mathbf{N}_{\mathrm{shot}}
+
\textcolor{blue}{\mathbf{N}_{\mathrm{sys}}}
\right), \\
\mathbf{X}^{d}_\ell
&=
\textcolor{blue}{\mathsf{T}_{\Delta_\ell+\varepsilon_\ell}}
\!\left(
\textcolor{blue}{\mathcal{G}_{\mathbf{h}}}\big(
\mathcal{X}(\cdot,\cdot,\ell)
\big)
\right), 
\mathbf{M}^{d}_\ell
=
\textcolor{blue}{\mathsf{T}_{\Delta_\ell+\varepsilon_\ell}}
\!\left(
\textcolor{blue}{\mathbf{M}^{d}}
\right).
\end{aligned}
\end{equation}
\vspace{-4pt}
}

Here, $\mathcal{G}_{\mathbf{h}}$ denotes optical blur governed by the PSF $\mathbf{h}$.
$\mathbf{M}^{d}$ represents the degraded coded mask accounting for edge softening,
non-uniform transmittance, and spectral-response variations.
Furthermore, $\mathbf{M}^{d}_\ell$ denotes the band-wise degraded mask.
$\mathsf{T}_{\Delta_\ell+\varepsilon_\ell}$ models spectral shearing with a slight geometric misalignment $\varepsilon_\ell$.
The total noise is decomposed into photon-shot noise $\mathbf{N}_{\mathrm{shot}}$
and system noise $\mathbf{N}_{\mathrm{sys}}$.
Finally, $\mathcal{Q}(\cdot)$ represents the sensor quantization process.
The \textcolor{blue}{colored terms} correspond to our simulated real-world degradations absent in existing benchmark.

As shown in Fig.~\ref{Sup_vis_realcassi_ben}, the simulated real-world measurements in our benchmark exhibit more complex and compounded degradations than those produced by the existing idealized pipeline.

\subsection{Real-world performance comparison under two pipelines}
\label{sup_pipeline}
The performance of the representative TSANet and the recent DPU under both the conventional pipeline (with only shot noise) and our pipeline is shown in Fig.~\ref{Sup_abla_benchmark_com}.
Models trained with our pipeline (denoted by *) produce noticeably cleaner backgrounds, fewer artifacts, and sharper structures on real data, indicating that our realistic degradation simulation effectively reduces the Sim2Real gap.
  
\subsection{More visualization of ablation on UPO}
\label{sup_upo}
Although stage-wise unfolding provides a coarse-to-fine reconstruction process, it does not inherently guarantee monotonic structural refinement under complex real-world degradations.
Intermediate predictions may still exhibit distortions that propagate across unfolding stages.
To address this, UPO imposes preference-based consistency along the unfolding trajectory.

As shown in Fig.~\ref{Sup_abla_dpo}, removing UPO leads to degraded reconstruction quality after injecting the physical structural prior.
This demonstrates that UPO guides RealCASSI to progressively reinforce reconstruction across stages

\subsection{Visual comparisons in RealCASSI-Benchmark}
\label{sup_vis_realcassi}
In Fig.\ref{sup_simu_all}, we present all sRGB projections of reconstructed HSIs by previous methods and our method.
The full-scene results in RealCASSI-Benchmark show that our method recovers finer spatial details and sharper edges.
Additionally, Figures \ref{Sup_vis_smu1}, \ref{Sup_vis_smu2}, \ref{Sup_vis_smu3}, and \ref{Sup_vis_smu4} show single-wavelength visualizations from 450 nm to 650 nm, demonstrating that our method consistently preserves fine spatial details across the entire spectral range.

\subsection{Visual comparisons in real-world scenes}
\label{sup_vis_realscene}
Figures \ref{Sup_vis_toy1}, \ref{Sup_vis_toy2}, \ref{Sup_vis_toy3}, and \ref{Sup_vis_toy4} presents all single-wavelength visualizations in real-world scenes.
Our method produces markedly cleaner and more perceptually faithful results by jointly modeling both types of degradations present in real CASSI systems.

\begin{figure*}[!t]
	\centering
	\includegraphics[width=\textwidth]{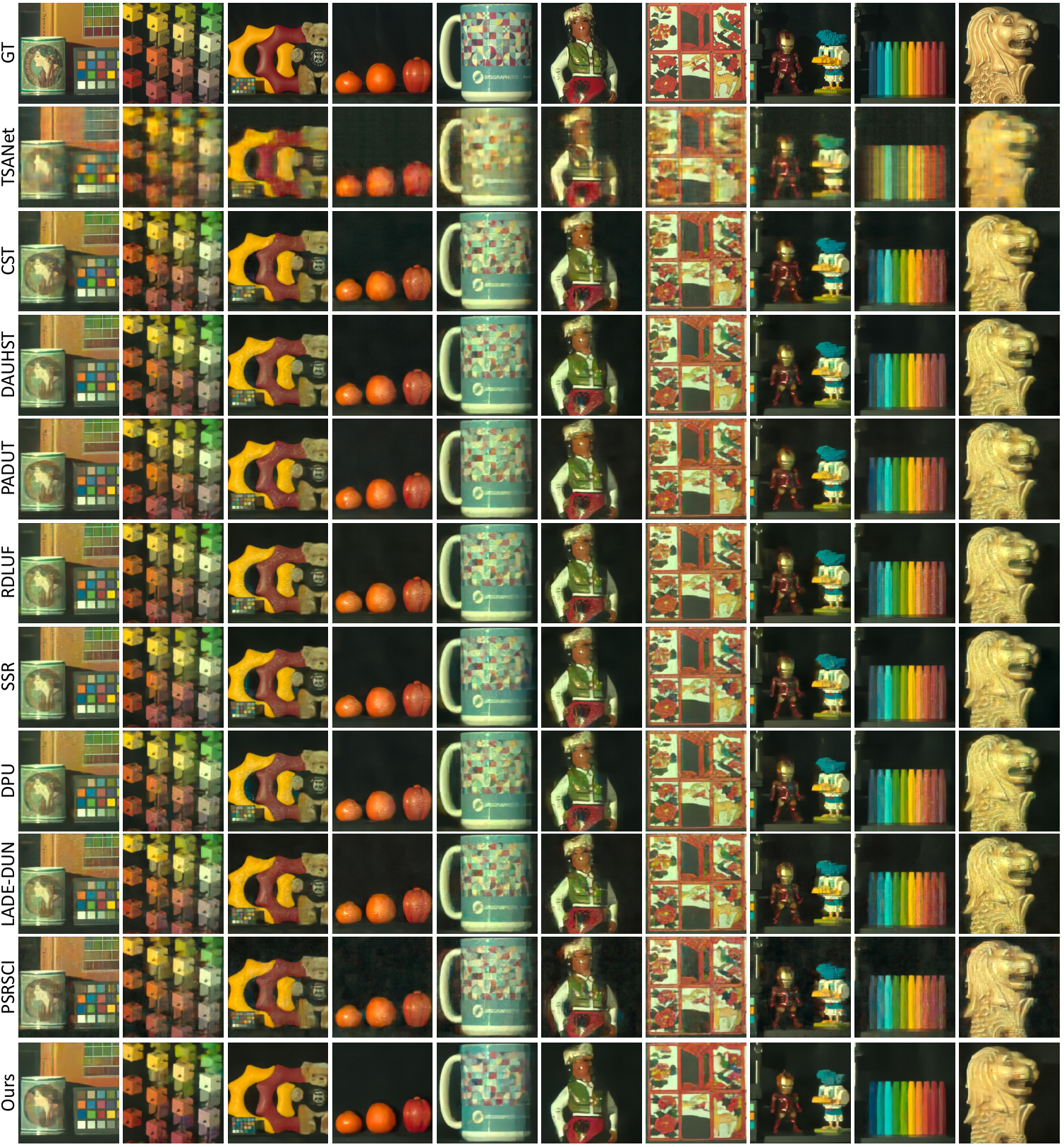}%
    \vspace{-0.2cm}
	\caption{ \textbf{ Reconstruction comparisons in RealCASSI-Benchmark.} All sRGB projections of reconstructed HSIs by previous methods and Ours. The full-scene results in RealCASSI-Benchmark demonstrate that Ours produces finer spatial details and sharper edges than others. }
	\label{sup_simu_all}
    \vspace{-0.2cm}
\end{figure*}

\begin{figure*}[!t]
	\centering
	\includegraphics[width=\textwidth]{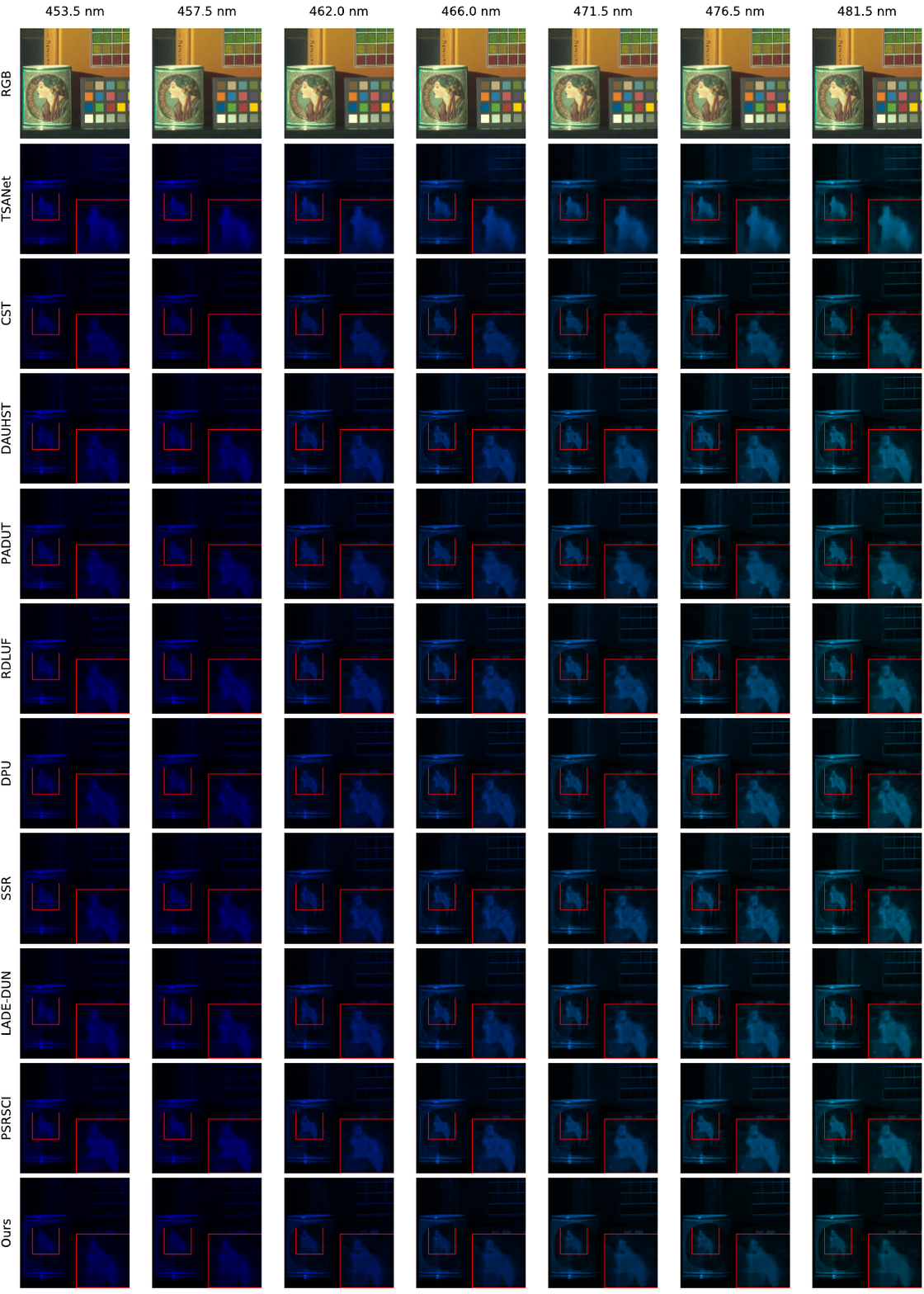}%
    \vspace{-0.2cm}
	\caption{\textbf{Visual comparisons in RealCASSI-Benchmark.} Single-wavelength reconstruction results are demonstrated.}
	\label{Sup_vis_smu1}
    \vspace{-0.2cm}
\end{figure*}

\begin{figure*}[!t]
	\centering
	\includegraphics[width=\textwidth]{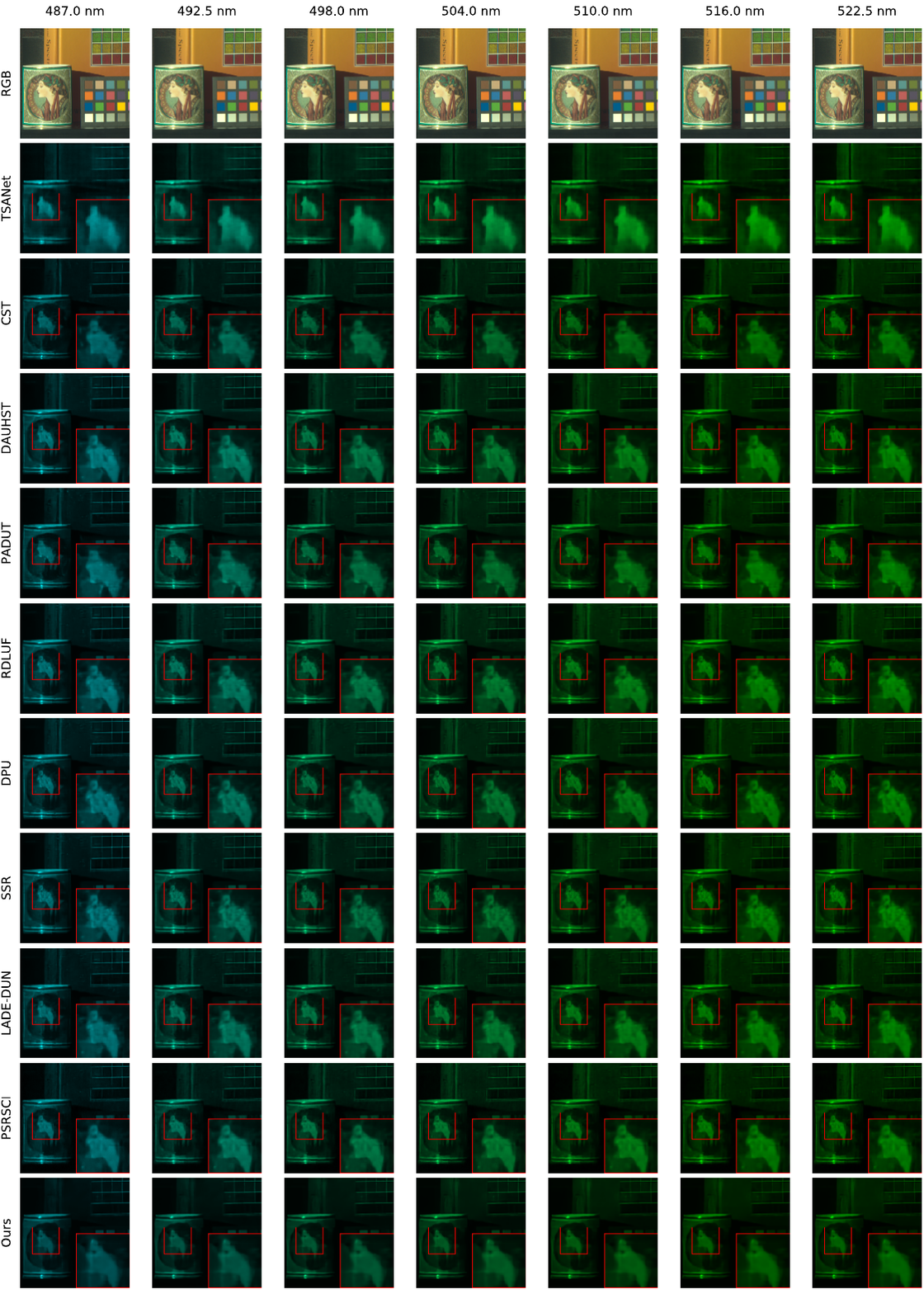}%
    \vspace{-0.2cm}
	\caption{\textbf{Visual comparisons in RealCASSI-Benchmark.} Single-wavelength reconstruction results are demonstrated.}
	\label{Sup_vis_smu2}
    \vspace{-0.2cm}
\end{figure*}

\begin{figure*}[!t]
	\centering
	\includegraphics[width=\textwidth]{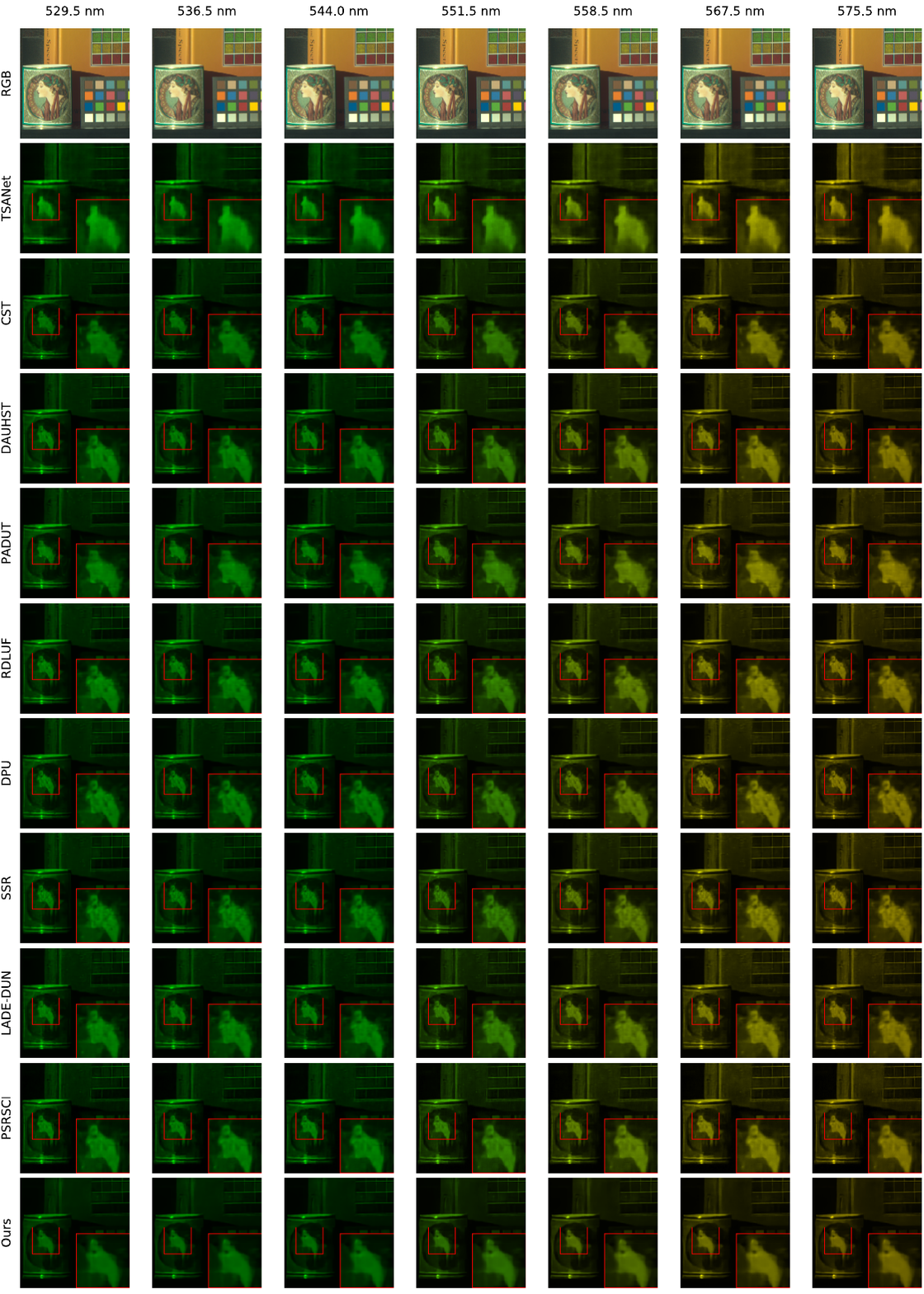}%
    \vspace{-0.2cm}
	\caption{\textbf{Visual comparisons in RealCASSI-Benchmark.} Single-wavelength reconstruction results are demonstrated.}
	\label{Sup_vis_smu3}
    \vspace{-0.2cm}
\end{figure*}

\begin{figure*}[!t]
	\centering
	\includegraphics[width=\textwidth]{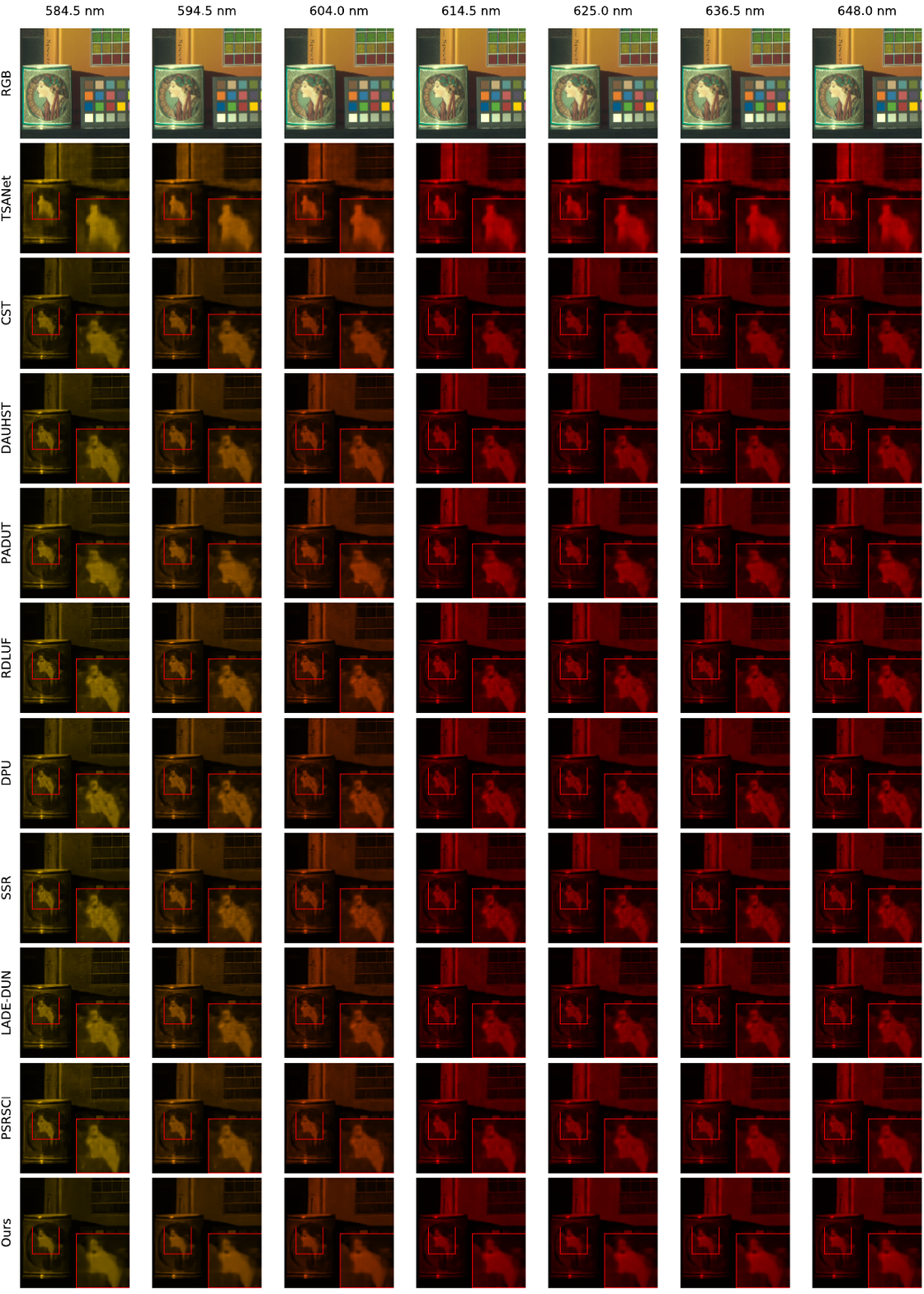}%
    \vspace{-0.2cm}
	\caption{\textbf{Visual comparisons in RealCASSI-Benchmark.} Single-wavelength reconstruction results are demonstrated.}
	\label{Sup_vis_smu4}
    \vspace{-0.2cm}
\end{figure*}

\begin{figure*}[!t]
	\centering
	\includegraphics[width=\textwidth]{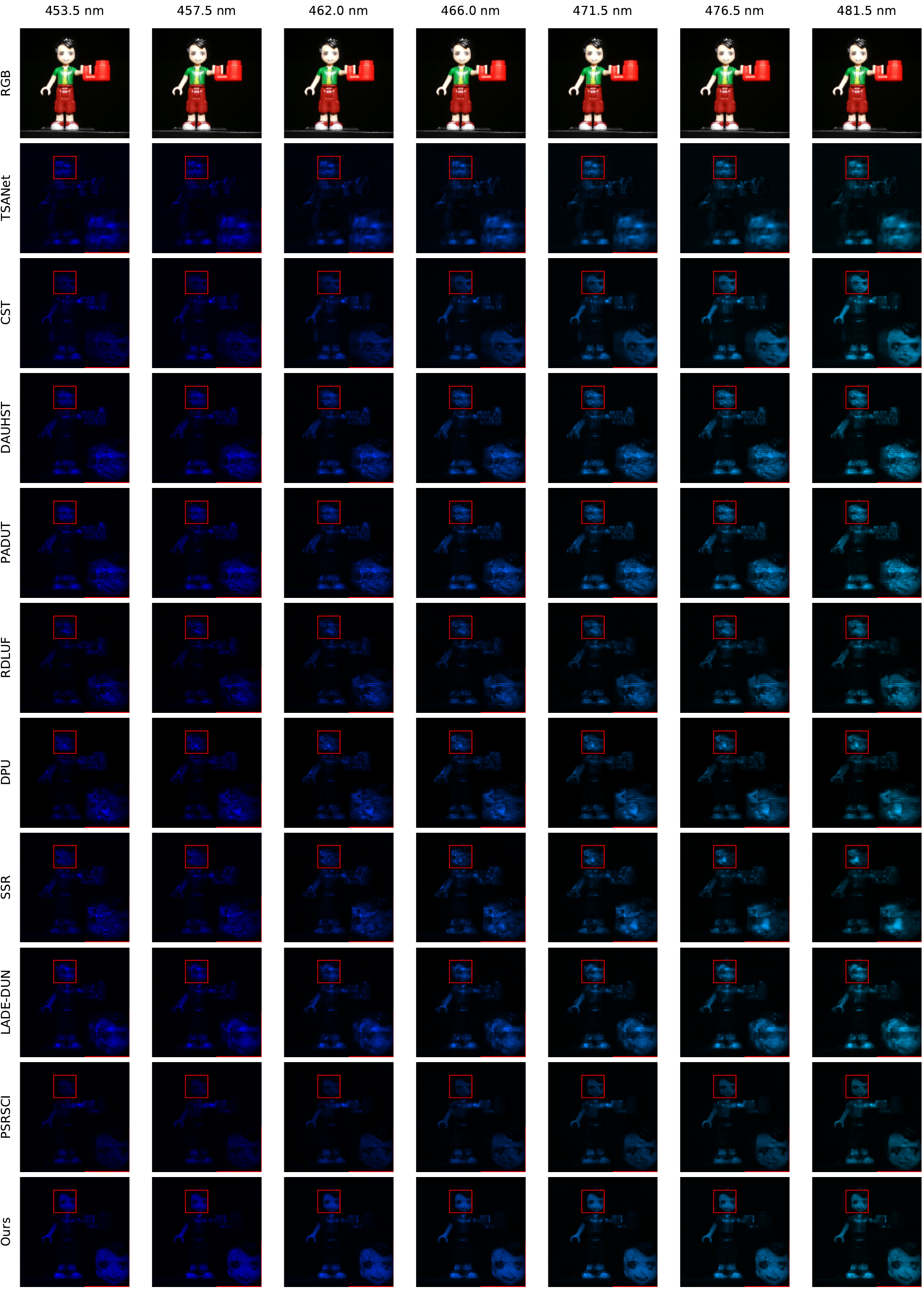}%
    \vspace{-0.2cm}
	\caption{\textbf{Visual comparisons in real-world scenes.} Single-wavelength reconstruction results are demonstrated.}
	\label{Sup_vis_toy1}
    \vspace{-0.2cm}
\end{figure*}

\begin{figure*}[!t]
	\centering
	\includegraphics[width=\textwidth]{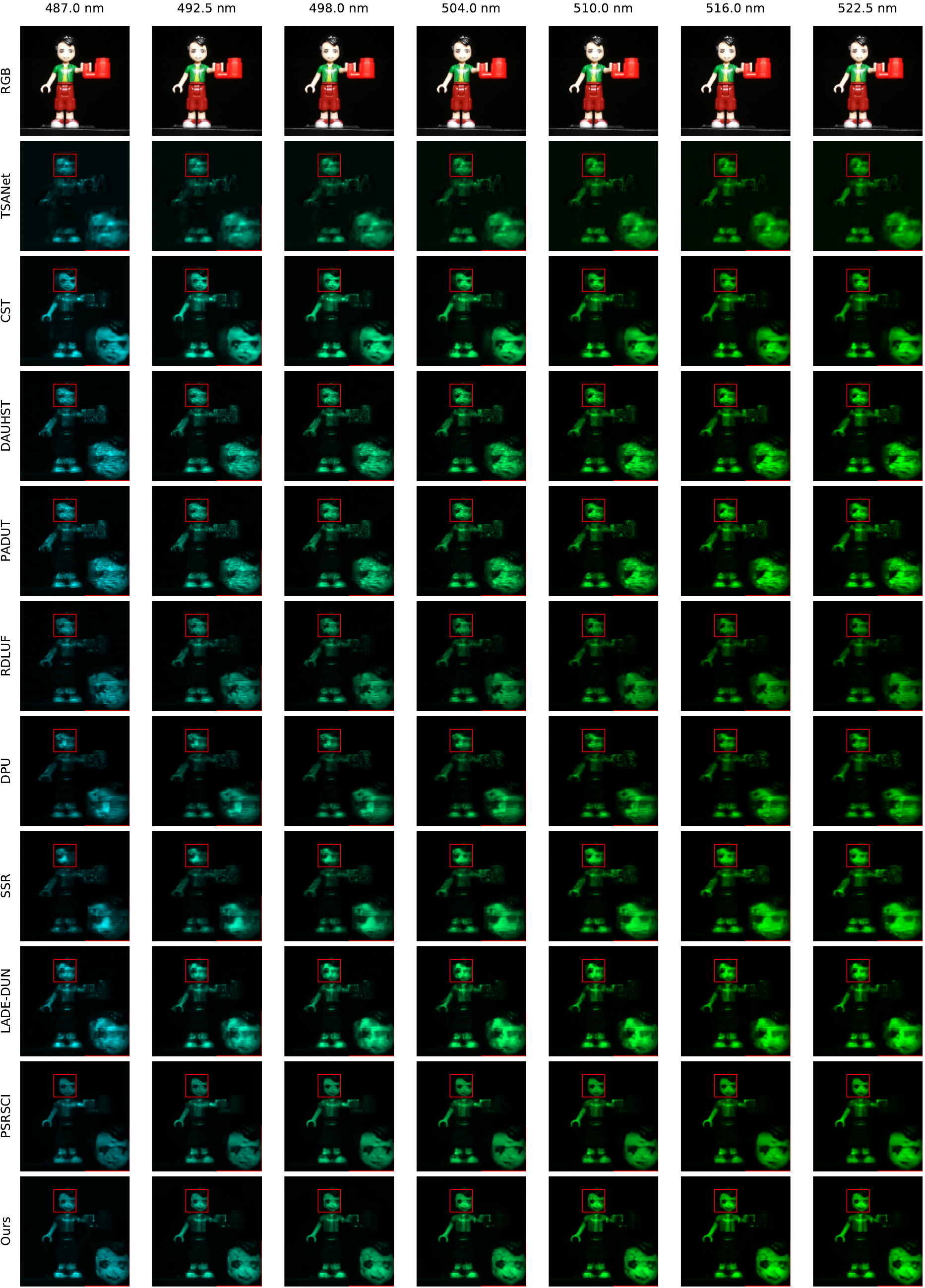}%
    \vspace{-0.2cm}
	\caption{\textbf{Visual comparisons in real-world scenes.} Single-wavelength reconstruction results are demonstrated.}
	\label{Sup_vis_toy2}
    \vspace{-0.2cm}
\end{figure*}

\begin{figure*}[!t]
	\centering
	\includegraphics[width=\textwidth]{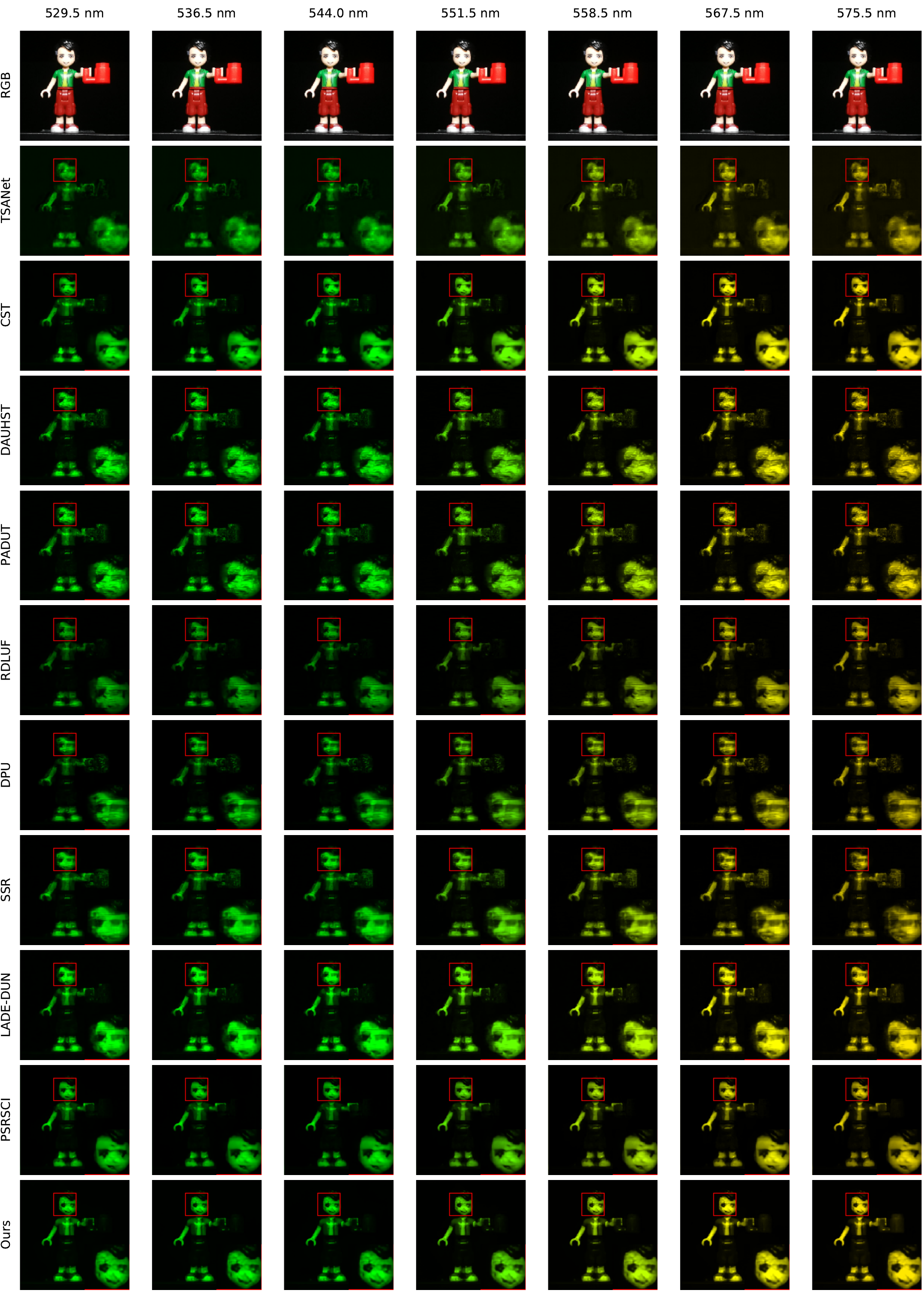}%
    \vspace{-0.2cm}
	\caption{\textbf{Visual comparisons in real-world scenes.} Single-wavelength reconstruction results are demonstrated.}
	\label{Sup_vis_toy3}
    \vspace{-0.2cm}
\end{figure*}

\begin{figure*}[!t]
	\centering
	\includegraphics[width=\textwidth]{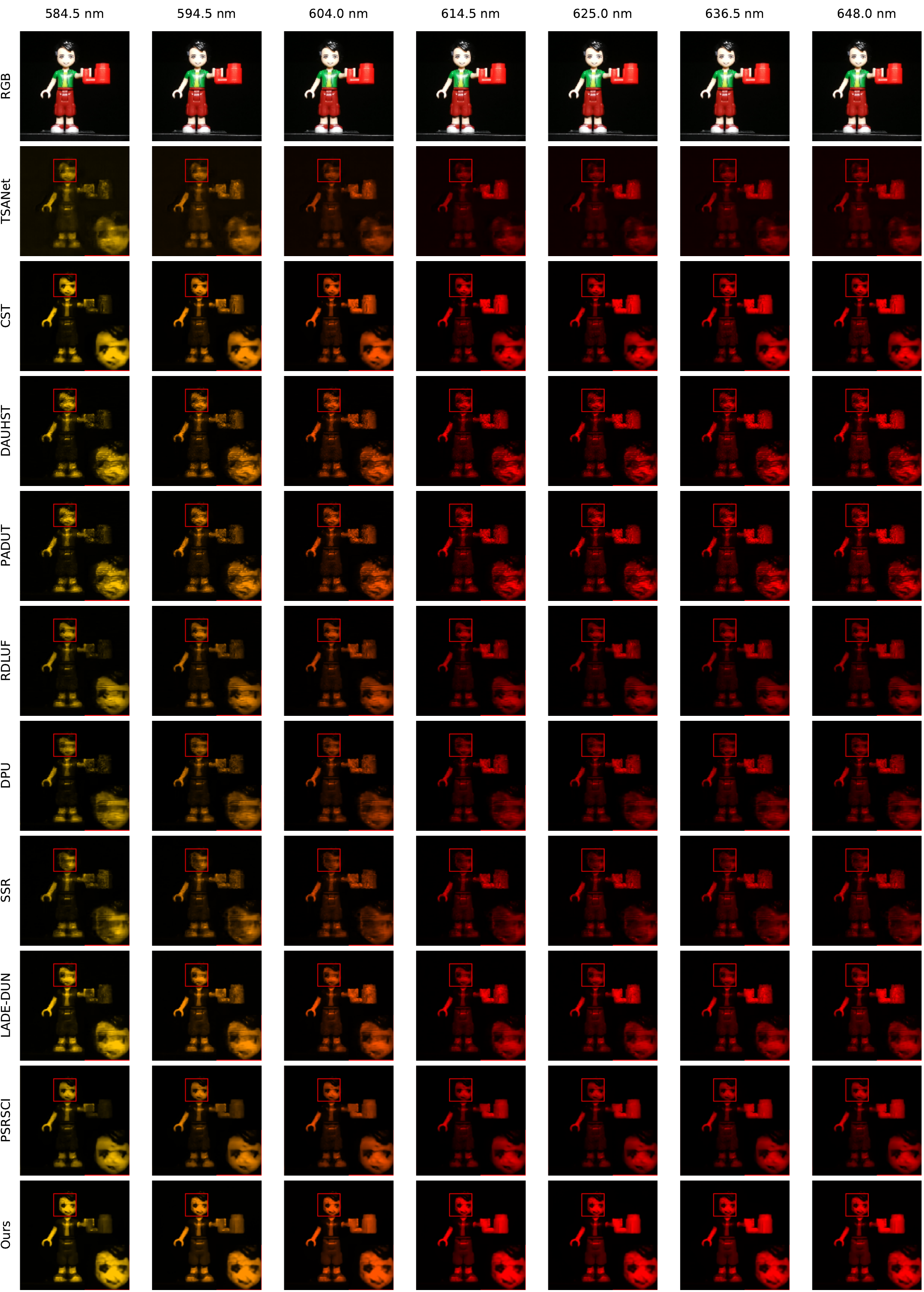}%
    \vspace{-0.2cm}
	\caption{\textbf{Visual comparisons in real-world scenes.} Single-wavelength reconstruction results are demonstrated.}
	\label{Sup_vis_toy4}
    \vspace{-0.2cm}
\end{figure*}

\end{document}